\documentclass{article}
\usepackage{float}
\PassOptionsToPackage{sort}{natbib}
\usepackage[preprint]{corl_2026}
\newcommand{\papertitle}{Neural Motion Generator: Learning Ordered Multi-Goal Motion without Demonstrations}

\newcommand{\paperauthors}{%
  Chen Yang$^{1,2}$ \quad Yueci Deng$^{1,2}$ \quad Zhiyuan Hong$^{3}$ \quad Xudong Han$^{2,4}$\\
  \textbf{Jian Chen}$^{2}$ \quad \textbf{Jietao Chen}$^{2}$ \quad \textbf{Kui Jia}$^{1,2}$ \quad \textbf{Guiliang Liu}$^{1}$\\
  $^{1}$The Chinese University of Hong Kong, Shenzhen \quad $^{2}$Dexforce\\
  $^{3}$Shanghai Jiao Tong University \quad $^{4}$Southern University of Science and Technology\\
  {\small$\{$\texttt{chenyang, yuecideng}$\}$\texttt{@link.cuhk.edu.cn} \quad $\{$\texttt{kuijia, liuguiliang}$\}$\texttt{@cuhk.edu.cn}}\\
  {\small\texttt{para-dox@sjtu.edu.cn} \quad $\{$\texttt{hanxudong, chenjian, chenjietao}$\}$\texttt{@dexforce.top}}%
}

\newcommand{\projecturl}{https://gs-world.github.io/nmg/}

\newcommand{\suppref}[1]{#1}
\usepackage{graphicx}
\usepackage{amsmath}
\makeatletter
\@ifclassloaded{acmart}{}{\usepackage{amssymb}}
\makeatother
\usepackage{booktabs}
\usepackage{multirow}
\usepackage{algorithm}
\usepackage{algpseudocode}
\usepackage{microtype}

\providecommand{\Description}[1]{}
\providecommand{\suppref}[1]{the supplementary material}
\newif\ifstandalonesupplement
\newcommand{\supplementterm}[2]{\ifstandalonesupplement#1 (#2)\else#2\fi}

\hypersetup{
  pdftitle={\papertitle},
  pdfauthor={Chen Yang, Yueci Deng, Zhiyuan Hong, Xudong Han, Jian Chen, Jietao Chen, Kui Jia, Guiliang Liu},
  pdfsubject={Preprint},
  pdfkeywords={Neural motion planning, Analytic policy gradients, Differentiable kinematics}
}
\newcommand{\arxivmathspacing}{%
  \setlength{\abovedisplayskip}{8pt plus 2pt minus 3pt}%
  \setlength{\belowdisplayskip}{8pt plus 2pt minus 3pt}%
  \setlength{\abovedisplayshortskip}{3pt plus 2pt minus 1pt}%
  \setlength{\belowdisplayshortskip}{5pt plus 2pt minus 1pt}%
}
\AddToHook{cmd/normalsize/after}{\arxivmathspacing}
\AddToHook{begindocument/end}{\arxivmathspacing}
\title{\papertitle}
\author{\paperauthors}
\begin{document}
\maketitle
\begin{abstract}
Developing robotic controllers for multi-stage manipulation requires both efficient learning and precise, reactive motion execution.
Existing neural motion planners rely on imitating costly trajectory datasets from offline solvers, while model-free reinforcement learning methods are sample-intensive and struggle to meet tight position and orientation tolerances across sequential stages.
To address these limitations, we propose Neural Motion Generator (NMG), which trains one closed-loop policy per robot from scratch using only the robot's kinematic model to reach ordered sequences of joint-space and gripper goals without demonstrations.
To construct feasible training tasks without an external planner, NMG reverses task generation by mapping bounded joint-space random walks through forward kinematics and discarding the paths, ensuring that every goal sequence is solvable with zero action labels.
NMG then optimizes an active-goal Transformer via full-horizon pathwise analytic policy gradients (APG) across closed-loop rollouts, keeping per-step compute constant regardless of sequence length and satisfying strict multi-goal tolerances where PPO achieves less than $1\%$ success under the same training budget.
Evaluated zero-shot on unseen requests in our multi-arm benchmark (NMG-Bench) across 6- and 7-DoF arms, NMG exceeds $98\%$ free-space arrival at $0.30$\,ms per control step, runs several times faster per query than GPU trajectory optimization, generalizes to longer unseen sequences, and recovers online from large joint disturbances.
On multi-stage manipulation tasks, NMG matches trajectory optimization and differential inverse kinematics on 7-DoF pick-and-place and outperforms both on the non-redundant 6-DoF arm.
\par\smallskip\noindent\textbf{Project page:} \url{\projecturl}

\end{abstract}
\section{Introduction}
\label{sec:introduction}

\begin{figure*}[t]
  \centering
  \includegraphics[width=0.99\linewidth]{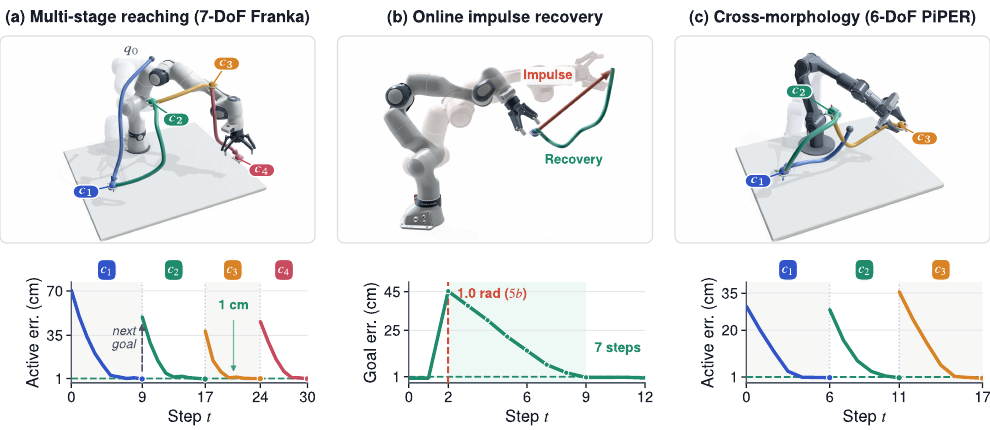}
  \caption{\textbf{Closed-loop multi-goal motion without demonstrations.}
  Trained from URDF kinematics alone, one closed-loop policy per robot executes ordered sequences at constant per-step compute:
  (a)~7-DoF Franka FR3 reaching four ordered $\mathrm{SE}(3)$ goals and advancing upon entering the $1$\,cm arrival band;
  (b)~online recovery from a $1.0$\,rad ($5b$) joint impulse in $7$ steps without replanning; and
  (c)~the same recipe on a 6-DoF PiPER V100 executing a three-stage $\mathrm{SE}(3)$ sequence.}
  \label{fig:teaser}
  \Description{Three-column horizontal figure pairing unobstructed 3D robot rollouts on top with aligned TCP error curves below. Column (a): 7-DoF Franka FR3 reaching four ordered SE(3) goals c1 to c4 with active TCP error dropping below 1 cm at steps 9, 17, 24, and 30. Column (b): Franka FR3 recovering online from a 1.0 rad (5b) inward joint impulse back inside 1 cm tolerance in 7 steps. Column (c): 6-DoF PiPER V100 executing a three-stage SE(3) sequence c1 to c3 settling inside 1 cm at steps 6, 11, and 17.}
\end{figure*}

As robots move toward autonomous operation in real-world environments, their ability to reliably execute multi-stage manipulation tasks becomes increasingly important~\citep{james2020rlbench,chi2023diffusionpolicy,huang2025rekep}. Such tasks require robots to satisfy diverse motion constraints across consecutive stages while adapting to environmental changes and execution errors in real time.
For instance, consider a robot arm reaching for a mug handle, lifting and carrying the mug, tilting it to pour, and returning to a home configuration.
Each stage constrains motion differently: approaching or aligning with the handle may fix only gripper position or orientation, lifting and pouring require the full 6-DoF gripper pose within tight centimeter and angular tolerances, and returning home specifies joint angles directly.
Choices at one stage also affect the next, since an awkward arrival posture can leave joints near their limits during the following move~\citep{liegeois1977automatic,chan1995weighted}.
Ideally, a single closed-loop policy would execute such sequences reactively without online replanning, stepping directly from the current robot state as in reactive motion control~\citep{bhardwaj2022storm,fishman2023motion}: at each control step, it reads the current state and active goal, commands a bounded joint update, and switches to the next goal upon arrival (Figure~\ref{fig:teaser}).

Developing such a controller remains challenging, as existing approaches struggle to jointly achieve low runtime latency, high goal-reaching precision, and demonstration-free training.
Sampling-based planners~\citep{kuffner2000rrtconnect} and trajectory optimizers such as TrajOpt~\citep{schulman2013trajopt} and cuRobo~\citep{sundaralingam2023curobo} compute accurate motions, but pay per-query search or optimization costs whenever task conditions change or disturbances occur.
Differential inverse kinematics (IK) controllers~\citep{wampler1986manipulator} step cheaply at control rate through local Jacobian updates, but relying on local linear approximations can cause stalls near joint limits or kinematic singularities, particularly under coupled position and orientation constraints.
Neural motion planners amortize planning into fast policy inference~\citep{qureshi2021mpnet}, but typically depend on large trajectory datasets tailored to specific planners, robot embodiments, and goal representations~\citep{fishman2023motion,dalal2025neuralmp}.
Model-free reinforcement learning such as PPO~\citep{schulman2017ppo} removes the need for demonstrations, but explores through random action noise that rarely brings all active position and orientation channels inside strict tolerances simultaneously, stalling on early stages.
These limitations motivate a fundamental question:
\textit{Can one closed-loop policy per robot learn from scratch to accurately execute sequential goals with heterogeneous constraints, without trajectory demonstrations or online planning?}

We answer this question with \textbf{Neural Motion Generator (NMG)}, which trains a reactive multi-goal policy from random initialization using only the robot's kinematic model (URDF). Our key insight is that the URDF's joint limits and closed-form differentiable forward kinematics (FK) provide both feasibility structure and exact analytical gradients to guide learning without external expert supervision. Building on this insight, NMG addresses three fundamental challenges in demonstration-free learning (Figure~\ref{fig:overview}).
First, training from scratch requires feasible multi-goal tasks, yet randomly sampled target poses often admit no valid path within the step budget, and filtering them with a conventional planner would reintroduce offline solver supervision. NMG instead reverses task generation by sampling bounded random walks in joint space, mapping the visited configurations through FK to define mixed-type goals, and discarding the walks so every task is solvable with zero action labels.
Second, to cross strict $10$\,mm position and $0.1$\,rad orientation tolerances where stochastic exploration stalls, NMG optimizes goal-reaching accuracy directly via full-horizon analytic policy gradients (APG)~\citep{wiedemann2023apg}. Specifically, NMG differentiates arrival costs through closed-loop rollouts, including forward kinematics, joint clipping, and state feedback, without horizon truncation or a learned value critic.
Third, NMG introduces a normalize-then-mask Transformer to accommodate heterogeneous goal constraints and variable-length sequences in one network. Conditioning only on the current robot state and active goal keeps per-step compute constant at $O(1)$ with respect to sequence length, while standardizing continuous goal features on active-channel statistics before masking unused fields to zero avoids cross-modality bias.

To validate NMG, we train separate policies from scratch for a redundant 7-DoF Franka FR3 arm and a non-redundant 6-DoF PiPER V100 arm, and evaluate both zero-shot on NMG-Bench, an independent multi-arm benchmark spanning free-space and manipulation-derived goal sequences.
Under the same training budget on Franka, APG reaches $86.9\%$ strict multi-goal validation success, compared with less than $0.6\%$ for PPO.
On unseen free-space goal sequences, NMG exceeds $98\%$ arrival success on both arms, matching cuRobo within one percentage point even after TOPPRA~\citep{pham2017toppra} retiming to enforce velocity and acceleration limits, while requiring only $0.30$\,ms per control step.
NMG also substantially outperforms closed-loop differential IK on 7-DoF full-pose sequences, generalizes zero-shot to longer unseen sequences, and recovers online from large joint disturbances.
On multi-stage manipulation tasks, NMG matches cuRobo and differential IK on 7-DoF pick-and-place motions and outperforms both overall on the non-redundant 6-DoF PiPER arm.

\paragraph{Contributions.} Our key contributions are presented as follows:\nopagebreak
\begin{itemize}
  \item We develop a demonstration-free training framework for ordered multi-goal motion generation that pairs joint-walk task generation with full-horizon APG.
  \item We propose a normalize-then-mask Transformer policy that conditions only on the current state and active goal, handling Joint, Position, Orientation, and FullPose goals in any order at constant $O(1)$ per-step compute and generalizing zero-shot to longer unseen sequences.
  \item We establish NMG-Bench across 6- and 7-DoF robot embodiments, and systematically evaluate NMG against trajectory optimization and IK methods in terms of motion accuracy, disturbance recovery, and computational efficiency.
\end{itemize}

\section{Related Work}
\label{sec:related-work}

\paragraph{Classical motion planning and local control.}
Sampling-based planners such as RRT-Connect~\citep{kuffner2000rrtconnect} search joint space by growing random trees, offering probabilistic completeness without prior training.
Trajectory optimizers such as TrajOpt~\citep{schulman2013trajopt} and cuRobo~\citep{sundaralingam2023curobo} instead minimize smoothness, goal, and collision costs over an entire path, often paired with TOPPRA~\citep{pham2017toppra} afterward to satisfy velocity and acceleration limits, while sampling-based MPC such as STORM~\citep{bhardwaj2022storm} replans short rollouts online on the GPU.
Although reliable, all of these methods solve a new search or optimization problem at runtime.
Differential IK and local QP controllers~\citep{wampler1986manipulator,chan1995weighted,liegeois1977automatic} avoid per-query planning by computing a joint increment from the local Jacobian at each control step, but local linearizations can stall when joint limits and singularities put position and orientation objectives in conflict.
NMG executes a single forward pass per control step like differential IK, while learning multi-step coordination offline across complete rollouts.

\paragraph{Neural motion planners.}
Most neural motion planners amortize planning by imitating trajectories generated offline by classical solvers.
Learned sampling networks such as MPNet~\citep{qureshi2021mpnet} bias tree search toward promising regions, trajectory diffusion models~\citep{carvalho2025motion} denoise full joint paths, and reactive policies~\citep{fishman2023motion,dalal2025neuralmp,chi2023diffusionpolicy} map observations directly to control steps.
Because supervision comes from an external planner, policy quality is bounded by the teacher and training datasets must be regenerated whenever the robot morphology or goal specification changes.
Physics-informed neural time fields~\citep{ni2023ntfields,ni2023progressive} avoid expert trajectories by learning arrival-time functions from wave-propagation losses, yet still rely on iterative gradient descent at test time to extract a path.
In contrast, NMG trains a direct closed-loop policy without offline planner trajectories or test-time optimization.

\paragraph{Constrained and multi-stage motion generation.}
Prior work handles constrained or multi-stage motion in several ways.
Manifold-planning networks~\citep{qureshi2022compnetx,sutanto2021ecomann} learn projections onto task constraints from planned paths, while compositional diffusion and energy-based planners~\citep{yang2023diffusion,luo2024potential,tong2026adcs} combine multiple constraint potentials through iterative sampling at inference time.
At the task level, ReKep~\citep{huang2025rekep} chains manipulation stages by solving keypoint optimization problems online, and ConGraspXL~\citep{zhang2026congraspxl} trains reinforcement learning policies guided by reference motions.
Unlike these approaches, NMG handles ordered sequences mixing Joint, Position, Orientation, and FullPose goals in one network without planned paths, reference motions, or online optimization.
Existing benchmarks likewise target either single-goal obstacle avoidance~\citep{moll2015benchmarking,chamzas2022motionbenchmaker} or full contact manipulation~\citep{james2020rlbench,gu2023maniskill2}, motivating NMG-Bench to evaluate ordered multi-goal reaching in isolation.

\paragraph{Policy learning with differentiable simulation.}
Whereas model-free RL estimates gradients from stochastic action sampling, APG~\citep{wiedemann2023apg} computes first-order policy gradients by backpropagating trajectory costs directly through differentiable dynamics.
In contact-rich tasks such as locomotion and dexterous manipulation, impacts make long-horizon gradients discontinuous or high-variance~\citep{suh2022differentiable}, motivating short backpropagation windows paired with a learned critic~\citep{xu2022accelerated,georgiev2024ahac,gao2024agpo,deng2026backpropagating}.
Kinematic motion has no contact discontinuities, allowing gradients to propagate cleanly over an entire multi-stage rollout without horizon truncation or a value critic.
Closest to our work, ELMP~\citep{li2026elmp} uses full-horizon kinematic gradients to fine-tune a single-goal policy initialized by behavior cloning.
We instead train multi-goal policies from random initialization by pairing full-horizon kinematic APG with joint-walk goal sampling, and compare APG directly against matched PPO from scratch.
\section{Method}
\label{sec:method}

\begin{figure*}[t]
  \centering
  \includegraphics[width=0.99\linewidth]{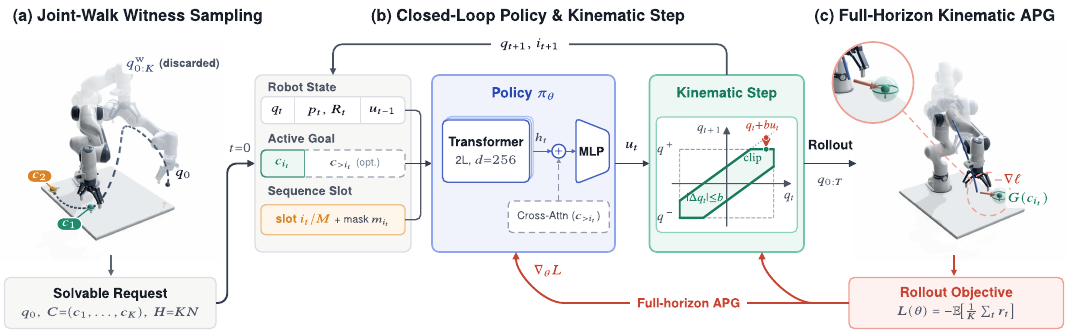}
  \caption{\textbf{Overview of NMG.}
  (a)~Bounded joint-space random walks $q_{0:K}^{\mathrm{w}}\in\mathcal{Q}$ generate solvable mixed-type goal sequences $(q_0, C)$ before discarding the witness paths.
  (b)~At each step $t$, $\pi_\theta$ maps the current state, active goal $c_{i_t}$, and sequence slot to $u_t$, closing the loop via clipped joint updates and arrival-driven switching.
  (c)~Full-horizon pathwise APG differentiates rollout loss $L(\theta)$ through FK, clipping, and state feedback over all $T\le H$ steps without a critic.}
  \label{fig:overview}
  \Description{Three horizontally aligned stages on a white canvas. Stage (a) shows a 3D Franka arm along a dashed joint-walk witness curve through goals c1 and c2, with the witness discarded into a Solvable Request card (q_0, C, H=KN). Stage (b) shows three aligned cards: a step-t Inputs tray (Robot State, Active Goal with optional lookahead, Sequence Slot), an indigo Policy card (2-layer Transformer, optional Cross-Attn residual, MLP), and an emerald Kinematic Step card containing an exact clipped step-bound plot q_{t+1}=clip(q_t+b u_t, q^-, q^+) with a top closed-loop feedback arch back to Inputs. Stage (c) shows a 3D multi-step Franka rollout converging into the arrival tolerance well G(c_{i_t}) with an inner circular close-up loupe, feeding into a Rollout Objective card and a bottom terracotta Full-horizon APG gradient flow back into Kinematic Step and Policy.}
\end{figure*}

Classical and offline neural motion planners compute an entire multi-stage trajectory before execution, requiring a new planning solve for each query and replanning whenever targets move or disturbances occur.
NMG instead treats ordered multi-goal motion generation as online closed-loop control (Figure~\ref{fig:overview}): at each control step, a single policy $\pi_\theta$ maps the current arm state and active goal to a bounded joint update, advancing to the next goal as soon as the active tolerances are met.
We first formalize this closed-loop rollout problem (Section~\ref{sec:formulation}) and describe our constant-compute Transformer policy for mixed joint-space and Cartesian goal sequences (Section~\ref{sec:mechanism}).
We then show how to train $\pi_\theta$ from random initialization using only the robot's kinematic model, generating solvable training tasks from joint-space random walks without an external planner (Section~\ref{sec:sampling}) and optimizing the policy with full-horizon analytic policy gradients (APG) across complete rollouts (Section~\ref{sec:apg}).

\subsection{Problem Formulation and Closed-Loop Rollout}
\label{sec:formulation}

Our goal is to move a robot arm from an initial joint configuration $q_0$ through an ordered sequence of $K$ goals $C=(c_1,\ldots,c_K)$ within a budget of $H$ control steps, while obeying joint limits and step-size bounds throughout execution.
Consider a fixed-base robot arm with $n$ revolute joints, lower and upper joint limits $q^-,q^+\in\mathbb{R}^n$ defining the valid configuration space $\mathcal{Q}=\{q\in\mathbb{R}^n : q^-\le q\le q^+\}$, and per-step joint-increment bound $b\in(0,\infty)^n$.
Differentiable forward kinematics (FK), obtained directly from the robot's URDF, maps any configuration $q\in\mathcal{Q}$ to the 3D position $p(q)\in\mathbb{R}^3$ and orientation $R(q)\in\mathrm{SO}(3)$ of the gripper's tool center point (TCP).

Different stages of a manipulation task constrain different aspects of motion: approaching an object may specify only gripper position or tool orientation, grasping and pouring fix the full 6-DoF gripper pose, and returning home specifies a target joint configuration.
To represent all four goal types in a single format, we write each goal as $c_i=\bigl(p_i^\star,R_i^\star,q_i^\star,m_i\bigr)$, pairing a target TCP position $p_i^\star\in\mathbb{R}^3$, target TCP orientation $R_i^\star\in\mathrm{SO}(3)$, and target joint configuration $q_i^\star\in\mathcal{Q}$ with a binary mask $m_i=(m_{p,i},m_{R,i},m_{q,i})\in\{0,1\}^3$ that indicates which channels are active, storing neutral defaults in unused fields.
Depending on which channels $m_i$ activates, $c_i$ specifies a \emph{Position} goal on $p_i^\star$, an \emph{Orientation} goal on $R_i^\star$, a \emph{FullPose} goal on both $p_i^\star$ and $R_i^\star$, or a \emph{Joint} goal on $q_i^\star$, allowing a sequence $C$ to mix task-space and joint-space goals in any order.
A configuration $q\in\mathcal{Q}$ satisfies goal $c_i$, written $q\in G(c_i)$, when all active tolerances selected by $m_i$ hold simultaneously:
\begin{equation}
  \begin{aligned}
    \|p(q)-p_i^\star\|_2 &\le \epsilon_p && (\text{if } m_{p,i}=1),\\
    \angle\bigl(R(q)^{\top}R_i^\star\bigr) &\le \epsilon_R && (\text{if } m_{R,i}=1),\\
    \|q-q_i^\star\|_\infty &\le \epsilon_q && (\text{if } m_{q,i}=1),
  \end{aligned}
  \label{eq:arrival-set}
\end{equation}
where $\angle(R(q)^{\top}R_i^\star)$ is the geodesic rotation angle in radians between $R(q)$ and $R_i^\star$, $\|q-q_i^\star\|_\infty$ is the maximum per-joint error, and $(\epsilon_p,\epsilon_R,\epsilon_q)$ are strict position, orientation, and joint tolerances.
FullPose goals fix all six Cartesian degrees of freedom, whereas Position and Orientation goals leave redundant degrees of freedom so many different joint configurations satisfy $G(c_i)$.
Because of this redundancy, the joint posture used to reach an early goal affects how easily the arm can reach later goals without running into joint limits.

\paragraph{Closed-loop execution.}
Given a multi-goal task $(q_0,C,H)$ with $q_0\in\mathcal{Q}$, a valid solution is a trajectory $(q_0,\ldots,q_T)$ of length $T\le H$ that stays in $\mathcal{Q}$, obeys $|q_{t+1}-q_t|\le b$, and visits $G(c_1),\ldots,G(c_K)$ in order.
NMG executes $(q_0,C,H)$ step-by-step in closed loop using an active-goal index $i_t\in\{1,\ldots,K+1\}$ initialized to $i_0=1$ (Figure~\ref{fig:overview}b).
Let $p_t=p(q_t)$ and $R_t=R(q_t)$ be the current TCP pose and $u_{t-1}\in(-1,1)^n$ the previous normalized action, initialized to $u_{-1}=0$.
At each control step $t<H$ while $i_t\le K$, our default policy receives observation $o_t=\bigl((q_t,p_t,R_t,u_{t-1}),\,c_{i_t},\,i_t\bigr)$, which is extended with upcoming goals $c_{>i_t}$ only in the lookahead ablation of Section~\ref{sec:mechanism}.
Including $(p_t,R_t)$ directly in the state means the network does not need to approximate nonlinear FK internally when tracking Cartesian goals, and including $u_{t-1}$ helps produce smooth step-to-step updates.
The arm configuration and active-goal index update according to
\begin{equation}
  \begin{aligned}
    u_t &= \pi_\theta(o_t),\\
    q_{t+1} &= \operatorname{clip}\bigl(q_t+b\odot u_t,\,q^-,\,q^+\bigr),\\
    i_{t+1} &= i_t+\mathbf{1}\bigl[q_{t+1}\in G(c_{i_t})\bigr],
  \end{aligned}
  \label{eq:rollout}
\end{equation}
where $u_t\in(-1,1)^n$ is the normalized action, $\odot$ denotes elementwise multiplication, and $\operatorname{clip}$ clamps each joint $j$ to $[q_j^-,q_j^+]$, guaranteeing $q_t\in\mathcal{Q}$ and $|q_{t+1}-q_t|\le b$ at every step.
At most one goal advances per step, and earlier goals do not need to stay satisfied once passed.
The rollout ends at step $T\le H$ as soon as all $K$ goals are reached at $i_T=K+1$, or when the step budget $T=H$ runs out.
Keeping discrete goal switching outside $\pi_\theta$ reduces the policy's job at every step to moving the current state into $G(c_{i_t})$, so the same feedback loop holds targets steadily after arrival and recovers online from joint disturbances without replanning.
When hardware execution also imposes joint velocity and acceleration limits, $(q_0,\ldots,q_T)$ can be time-parameterized afterward with TOPPRA~\citep{pham2017toppra} without changing the joint path or visited goals.

\subsection{Policy Architecture}
\label{sec:mechanism}

At each control step, $\pi_\theta$ maps $o_t$ to $u_t\in(-1,1)^n$ across all four goal types and any sequence length $K$ up to capacity $M$, using a normalize-then-mask goal encoding and a four-token Transformer that runs at constant $O(1)$ per-step compute (Figure~\ref{fig:policy-arch}; layer details in \suppref{Appendix~\ref{app:policy-representation}}).

\begin{figure*}[t]
  \centering
  \includegraphics[width=0.99\linewidth]{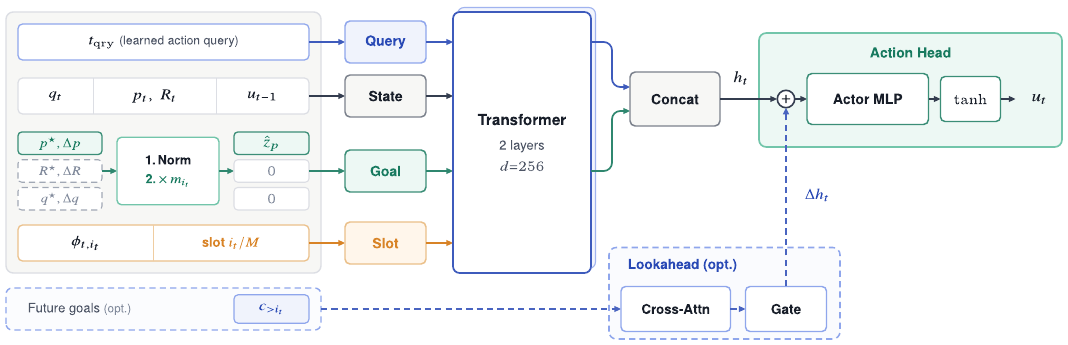}
  \caption{\textbf{Policy architecture.}
  A two-layer Post-LN Transformer processes four typed tokens per step at constant $O(1)$ compute: action query $t_{\mathrm{qry}}$, state $(q_t,p_t,R_t,u_{t-1})$, active goal $c_{i_t}$, and slot $\phi_{t,i_t}$.
  Goal targets and errors are standardized on active statistics \emph{before} multiplying by mask $m_{i_t}$ so unused channels become exact zero (Position goal shown).
  Concatenating the Query and Goal outputs forms $h_t$ for the actor MLP and $\tanh$ head; the optional lookahead branch (dashed; Section~\ref{sec:context-results}) adds a gated cross-attention residual $\Delta h_t$ over $c_{>i_t}$.}
  \label{fig:policy-arch}
  \Description{Unified left-to-right neural architecture diagram. On the left, four aligned token pathways enter a vertical two-layer Transformer (d=256): Query from learned t_qry, State from (q_t, p_t, R_t, u_{t-1}), Goal preceded inline by normalize-then-mask (standardizing active position target and error before multiplying by mask m_{i_t} so inactive orientation and joint channels become exact zero), and Slot from phi_{t,i_t}. From the right side of the Transformer, only the Query and Goal outputs enter Concat to form h_t, passing horizontally into a residual sum, Actor MLP, and tanh head to output u_t. Along the bottom dashed pathway, optional future goals c_{>i_t} flow left-to-right through Cross-Attn and Gate to add Delta h_t vertically into the residual sum.}
\end{figure*}

\paragraph{Normalize-then-mask goal representation.}
To put all four goal types into a shared feature vector, we form three channel vectors for each goal $c_i$ relative to the current state $(q_t,p_t,R_t)$: position features $z_{p,t,i}=[p_i^\star;\,p_i^\star-p_t]\in\mathbb{R}^6$, orientation features $z_{R,t,i}\in\mathbb{R}^8$ stacking sign-consistent unit quaternions for $R_i^\star$ and the relative rotation between $R_t$ and $R_i^\star$, and joint features $z_{q,t,i}=[q_i^\star;\,q_i^\star-q_t]\in\mathbb{R}^{2n}$.
Relative errors tell the policy which way and how far to move to reach $G(c_i)$, while absolute targets tell it where that goal sits in the workspace or joint range so it can avoid nearby joint limits and singularities.
Because positions, quaternions, and joint angles have different numerical scales, we standardize continuous inputs during training.
However, normalizing zero-padded vectors directly would include inactive default values in the running mean and variance and shift unused channels away from zero.
We therefore fit per-channel running standardization $\operatorname{norm}_k(\cdot)$ \emph{only} on active valid goals during training and multiply each channel by its mask bit $m_{k,i}$ \emph{after} standardization (\suppref{Appendix~\ref{app:policy-representation}}):
\begin{equation}
  \begin{aligned}
    \hat{z}_{t,i} &= \bigl[\,\hat{z}_{p,t,i};\,\hat{z}_{R,t,i};\,\hat{z}_{q,t,i}\,\bigr],\\
    \hat{z}_{k,t,i} &= m_{k,i}\,\operatorname{norm}_k(z_{k,t,i}),\quad k\in\{p,R,q\}.
  \end{aligned}
  \label{eq:norm-mask}
\end{equation}
For a Position goal, where only $m_{p,i_t}=1$, Equation~\ref{eq:norm-mask} outputs $[\hat{z}_{p,t,i_t};\,0;\,0]$ (Figure~\ref{fig:policy-arch}): active features stay standardized on their true distribution while inactive channels become exact zeros, avoiding cross-modality bias in shared linear layers.

\paragraph{Active-goal Transformer and optional lookahead.}
Attending over all $K$ goals in $C$ at every control step would make per-step compute grow as $O(K)$ and tie the policy to the maximum sequence length $K_{\mathrm{train}}$ seen during training.
Instead, a two-layer Post-LN Transformer encoder of width $d=256$ reads only four tokens at each step (Figure~\ref{fig:policy-arch}):
(1)~a learned \emph{Query} token $t_{\mathrm{qry}}$ that collects information across tokens to form the action,
(2)~a \emph{State} token projecting standardized $(q_t,p_t,R_t,u_{t-1})$,
(3)~a \emph{Goal} token projecting $[\hat{z}_{t,i_t};\,m_{i_t}]$ together with the continuous progress ratio $(i_t-1)/(M-1)$, and
(4)~a \emph{Slot} token projecting the per-stage descriptor $\phi_{t,i_t}$ together with learned goal-type and stage-index embeddings for $i_t\in\{1,\ldots,M\}$ (\suppref{Appendix~\ref{app:policy-representation}}).
Keeping both Goal and Slot gives the encoder a smooth progress ratio while sharing the same per-stage embedding format used by future goals in our lookahead variant.
We concatenate the encoder outputs at the Query and Goal positions to form the $512$-dimensional hidden vector $h_t$.

In our default policy, we set $\tilde{h}_t=h_t$ and pass it through a two-layer MLP and $\tanh$ head to output $u_t\in(-1,1)^n$.
Because redundant Position and Orientation goals admit many valid arrival postures, we also evaluate an optional $O(K)$ lookahead variant (Section~\ref{sec:context-results}) on the same backbone to test whether observing upcoming goals helps choose better intermediate postures.
In this variant, each remaining future goal in $c_{>i_t}$ is encoded from $[\hat{z}_{t,i};\,m_i]$, its goal-type embedding, and its relative step offset $i-i_t$; $h_t$ then attends over $c_{>i_t}$ via cross-attention and adds a residual $\Delta h_t$ scaled by a learned sigmoid gate $g(h_t)\in(0,1)$ initialized to $0.1$:
\begin{equation}
  \begin{aligned}
    \tilde{h}_t &= h_t + \Delta h_t,\qquad \Delta h_t = g(h_t)\,\mathrm{CrossAttn}(h_t,\,c_{>i_t}),\\
    u_t &= \tanh\!\bigl(\mathrm{MLP}_\theta(\tilde{h}_t)\bigr),
  \end{aligned}
  \label{eq:policy-head}
\end{equation}
with $\Delta h_t=0$ on the final goal $i_t=K$ and throughout our default policy.
When $\Delta h_t=0$, the four-token input has fixed size regardless of $K$ and tracks progress smoothly through $(i_t-1)/(M-1)$ while regularized zero-mean stage embeddings prevent overfitting to training indices, allowing policies trained on $K\le K_{\mathrm{train}}$ to generalize zero-shot to longer sequences up to capacity $M$ at constant per-step latency.

\subsection{Generating Solvable Training Sequences}
\label{sec:sampling}

Training $\pi_\theta$ from scratch without demonstrations requires a stream of diverse multi-goal tasks $(q_0,C,H)$ guaranteed to be solvable within $H$ control steps.
Sampling target poses directly in $\mathbb{R}^3\times\mathrm{SO}(3)$ cannot guarantee solvability: random Cartesian poses often lie outside the reachable workspace or require more than $H$ bounded joint steps to connect, whereas filtering poses with a motion planner would reintroduce offline solver supervision.
In joint space, by contrast, every configuration in $\mathcal{Q}$ is kinematically valid and per-step bounds are easy to enforce.
NMG therefore reverses task generation (Figure~\ref{fig:overview}a): given sequence length $K$ and per-goal step budget $N$ with total horizon $H=KN$, we sample a bounded random walk $(q_0^{\mathrm{w}},\ldots,q_K^{\mathrm{w}})$ in joint space, run FK at those configurations to define the goals $C$, and discard the walk before training.
We refer to $q_{0:K}^{\mathrm{w}}$ as \emph{witness} configurations because their existence certifies that the resulting task is solvable.

To balance single-type and mixed sequences, we first sample the number of distinct goal types uniformly from $\{1,\ldots,\min(4,K)\}$ and draw masks $m_1,\ldots,m_K$ from a random subset of that size; independent uniform draws at each stage would instead give single-type sequences probability $4^{1-K}$ and under-sample long pure-FullPose or pure-Joint tasks.
We then define an interior box $\mathcal{Q}_{\mathrm{in}}=[q^-+\delta_{\mathrm{in}},\,q^+-\delta_{\mathrm{in}}]\subset\mathcal{Q}$ inset by a small margin $\delta_{\mathrm{in}}$ so targets do not sit directly on the joint limits, draw $q_0^{\mathrm{w}}=q_0\in\mathcal{Q}_{\mathrm{in}}$, and sample $q_1^{\mathrm{w}},\ldots,q_K^{\mathrm{w}}$ sequentially using a log-uniform step scale on $[0,N]$ and boundary reflection:
\begin{equation}
  \begin{aligned}
    \rho_i &= (1+N)^{\xi_i}-1,\qquad \xi_i\sim\mathcal{U}(0,1),\\
    q_i^{\mathrm{w}} &= \operatorname{reflect}_{\mathcal{Q}_{\mathrm{in}}}\!\bigl(q_{i-1}^{\mathrm{w}}+\rho_i\,(b\odot s_i)\bigr),
  \end{aligned}
  \label{eq:witness-step}
\end{equation}
where $s_i\in[-1,1]^n$ perturbs a random subset of joints normalized to $\|s_i\|_\infty\le 1$, and $\operatorname{reflect}_{\mathcal{Q}_{\mathrm{in}}}$ reflects any joint angle that exceeds $\mathcal{Q}_{\mathrm{in}}$ back inside the box.
Perturbing random joint subsets rather than moving all $n$ joints together exposes $\pi_\theta$ to both localized few-joint motions, such as wrist rotations, and full-arm reconfigurations.
At the same time, sampling $\rho_i\in[0,N]$ log-uniformly concentrates training on fine near-goal arrivals, with a median of about $4.6$ steps when $N=30$, without losing full $N$-step moves.
Goal $c_i$ is read directly from $q_i^{\mathrm{w}}$ for a Joint goal or via FK for a Cartesian goal, redrawing Equation~\ref{eq:witness-step} if $q_{i-1}^{\mathrm{w}}\in G(c_i)$ so the previous configuration does not already satisfy the new goal.
Because coordinatewise reflection onto $\mathcal{Q}_{\mathrm{in}}$ never increases per-joint distance, consecutive witnesses satisfy $|q_i^{\mathrm{w}}-q_{i-1}^{\mathrm{w}}|\le \rho_i b\le Nb$, so $N$ equal linear steps between each pair stay in $\mathcal{Q}$, obey $b$, and visit all $K$ goals in order within $H=KN$ steps (Proposition~1 in \suppref{Appendix~\ref{app:sampler}}).
Because $q_{0:K}^{\mathrm{w}}$ is discarded rather than used as action labels, $\pi_\theta$ never imitates noisy random-walk motions and instead learns direct trajectories from rollout feedback.

\subsection{Policy Optimization via Full-Horizon APG}
\label{sec:apg}

Because each training task $(q_0,C,H)$ provides only target goals and no demonstration actions, $\pi_\theta$ learns entirely from closed-loop rollouts.
Drawing sequence lengths $K\in\{1,\ldots,K_{\mathrm{train}}\}$ uniformly, we unroll Equation~\ref{eq:rollout}, score each active step $t\in\{0,\ldots,T-1\}$ against the current goal $c_{i_t}$ before $i_t$ advances, and train $\pi_\theta$ to minimize the expected per-goal rollout loss $L(\theta)$:
\begin{equation}
  \begin{gathered}
    r_t=-\ell\bigl(q_{t+1},c_{i_t}\bigr)+\beta\,\mathbf{1}\bigl[q_{t+1}\in G(c_{i_t})\bigr],\\
    L(\theta)=-\mathbb{E}\!\left[\frac{1}{K}\sum_{t=0}^{T-1}r_t\right],
  \end{gathered}
  \label{eq:apg-objective}
\end{equation}
where $\ell(q,c)\ge 0$ is a smooth per-step distance cost and $\beta>0$ is a discrete arrival bonus awarded upon entering $G(c_{i_t})$.
Although $\mathbf{1}[q_{t+1}\in G(c_{i_t})]$ has zero derivative almost everywhere under APG, keeping $\beta$ in $r_t$ ensures that APG and model-free RL baselines optimize the exact same objective.
Dividing by $K$ keeps gradient magnitudes balanced between short and long sequences, and paying cost $\ell$ at every step until arrival encourages the arm to reach each goal both accurately and in few steps.

A simple linear or quadratic distance cost has weak gradients near tight tolerances $(\epsilon_p,\epsilon_R,\epsilon_q)$, whereas a narrow local cost has vanishing gradients when the arm starts far from the goal.
To keep informative gradients at both long and short range, we define $\ell(q,c_i)$ as a masked sum of multi-scale per-channel costs plus a worst-channel Cartesian term:
\begin{equation}
  \begin{aligned}
    \ell(q,c_i)
    &= m_{p,i}\,\ell_p(q,p_i^\star)
    + m_{R,i}\,\ell_R(q,R_i^\star)
    + m_{q,i}\,\ell_q(q,q_i^\star)\\
    &\quad + w_c\max\!\left\{m_{p,i}\frac{\tilde{e}_p}{\epsilon_p},\; m_{R,i}\frac{\tilde{e}_R}{\epsilon_R}\right\}.
  \end{aligned}
  \label{eq:step-cost}
\end{equation}
Here $w_c>0$ weights the worst-channel term, $(\tilde{e}_p,\tilde{e}_R)$ are smoothed position and rotation errors, and each channel cost $\ell_k$ pairs a global distance term with saturating exponential terms such as $1-\exp(-\tilde{e}_p^2/\sigma_p^2)$ (\suppref{Appendix~\ref{app:apg-objective}}).
The global terms pull the arm smoothly across the workspace, the saturating exponentials steepen gradients across the arrival thresholds $(\epsilon_p,\epsilon_R,\epsilon_q)$ while vanishing at zero error so the arm settles inside $G(c_i)$, and the $\max$ term penalizes whichever active Cartesian error lags behind on FullPose goals.

Optimizing $L(\theta)$ with model-free RL stalls on multi-goal sequences because stochastic action exploration rarely brings all active coordinates inside $(\epsilon_p,\epsilon_R,\epsilon_q)$ on the same step, leaving $i_t$ stuck on early stages.
Because $\pi_\theta$, elementwise clipping, closed-form FK, and $\ell$ are all smooth almost everywhere and free of contact discontinuities, we instead compute first-order gradients $\nabla_\theta L(\theta)$ directly via full-horizon analytic policy gradients (APG)~\citep{wiedemann2023apg}, backpropagating pathwise derivatives through all $T$ closed-loop steps without horizon truncation or a learned value critic (Figure~\ref{fig:overview}c).
Writing the differentiable rollout state as $x_t=(q_t,u_{t-1})$ and the clipped kinematic update of Equation~\ref{eq:rollout} as $x_{t+1}=F(x_t,u_t)$, differentiating $L(\theta)$ gives
\begin{equation}
  \begin{aligned}
    \nabla_\theta L(\theta)
    &= \mathbb{E}\!\left[\frac{1}{K}\sum_{t=0}^{T-1}\frac{\partial \ell(q_{t+1},c_{i_t})}{\partial q_{t+1}}\frac{dq_{t+1}}{d\theta}\right],\\
    \frac{dx_{t+1}}{d\theta}
    &= \left(\frac{\partial F}{\partial x_t} + \frac{\partial F}{\partial u_t}\frac{\partial u_t}{\partial x_t}\right)\frac{dx_t}{d\theta}
    + \frac{\partial F}{\partial u_t}\frac{\partial u_t}{\partial \theta},
  \end{aligned}
  \label{eq:apg-grad}
\end{equation}
with $dx_0/d\theta=0$ and $dq_{t+1}/d\theta$ denoting the joint-position block of $dx_{t+1}/d\theta$ (\suppref{Appendix~\ref{app:apg-objective}}).
In Equation~\ref{eq:apg-grad}, $\partial F/\partial x_t$ carries direct joint accumulation across steps, acting as the identity on unclipped joints and zero at active limits, while $(\partial F/\partial u_t)(\partial u_t/\partial x_t)$ captures closed-loop policy feedback through subsequent observations.
Differentiating $\ell$ through FK and state feedback gives exact per-joint descent directions across strict arrival tolerances.
Holding discrete switching indicators fixed in the backward pass while keeping $dx_t/d\theta$ unbroken across goal transitions $i_t\to i_t+1$ also propagates later-stage costs back to the redundant arrival postures chosen at earlier goals.
Clipping the global gradient norm before each parameter update stabilizes these full-horizon recursions across the entire $H=KN$ rollout without auxiliary critics or curriculum schedules (\suppref{Appendix~\ref{app:reproducibility}}).

\section{Experiments}
\label{sec:experiments}

\subsection{Experimental Setup}
\label{sec:experimental-setup}

\paragraph{Robots and training.}
We implement policy training and benchmark evaluation in EmbodiChain~\citep{embodichain2025}, a modular GPU-accelerated embodied simulation platform that provides parallel differentiable kinematics via Newton/Warp alongside unified robot assets, IK and TOPPRA solvers, and trajectory validators.
Using this setup, we train one policy from scratch for a 7-DoF Franka FR3 with a Robotiq 2F-140 gripper and one for a 6-DoF PiPER V100 with its parallel gripper.
Both policies use a two-layer, 256-wide Transformer with slot capacity $M=12$.
Training runs for 500M active environment steps (excluding post-termination steps) over $K=1,\ldots,8$ goals ($K_{\mathrm{train}}=8$) with $N=30$ steps per goal ($H=30K$ at a $10$\,ms control period), per-step joint-increment bound $b_j=0.2$\,rad, arrival bonus $\beta=1$, and fixed hyperparameters across all runs.
On Franka, NMG, PPO, and the lookahead variant each use three random seeds (2051--2053), while PiPER uses seed 2051.

\paragraph{Validation and model selection.}
Checkpoints are selected solely on each robot's frozen 2,048-request validation set ($256$ requests per $K\in\{1,\ldots,8\}$ drawn from the training sampler) under strict arrival tolerances $\epsilon_p=0.01$\,m, $\epsilon_R=0.1$\,rad, and $\epsilon_q=0.01$\,rad.
Unseen sequence lengths ($K=9\text{--}12$) and NMG-Bench are held out completely during training and model selection; all external evaluations run each robot's validation-selected seed-2051 checkpoint.

\paragraph{Baselines and metrics.}
On NMG-Bench we evaluate both \emph{raw} and TOPPRA-\emph{retimed} NMG against two offline planners and two online feedback controllers (\suppref{Appendices~\ref{app:planners} and~\ref{app:dls-baseline}}).
Among offline planners, cuRobo~\citep{sundaralingam2023curobo} optimizes sequential trajectory segments on the GPU while checking self-collision spheres and smoothing paths, whereas IK+TOPPRA solves IK along straight-line Cartesian paths on FullPose goals (or solves endpoint IK directly on Position and Orientation goals) before TOPPRA retiming.
Among online controllers, damped least-squares differential IK (\texttt{DLS}~\citep{wampler1986manipulator}) and its joint-limit-aware extension (\texttt{DLS-JL}~\citep{chan1995weighted,liegeois1977automatic}) run inside NMG's exact feedback loop with gains tuned solely on our validation set.
\emph{Geometric success} requires joint-limit satisfaction and strict ordered arrival on a densely subdivided path, while \emph{timed success} additionally requires a valid velocity- and acceleration-bounded time parameterization (\suppref{Appendix~\ref{app:nmg-bench}}).

\subsection{Learning from Scratch: APG versus PPO}
\label{sec:learning-results}

\begin{figure}[t]
  \centering
  \includegraphics[width=0.94\linewidth]{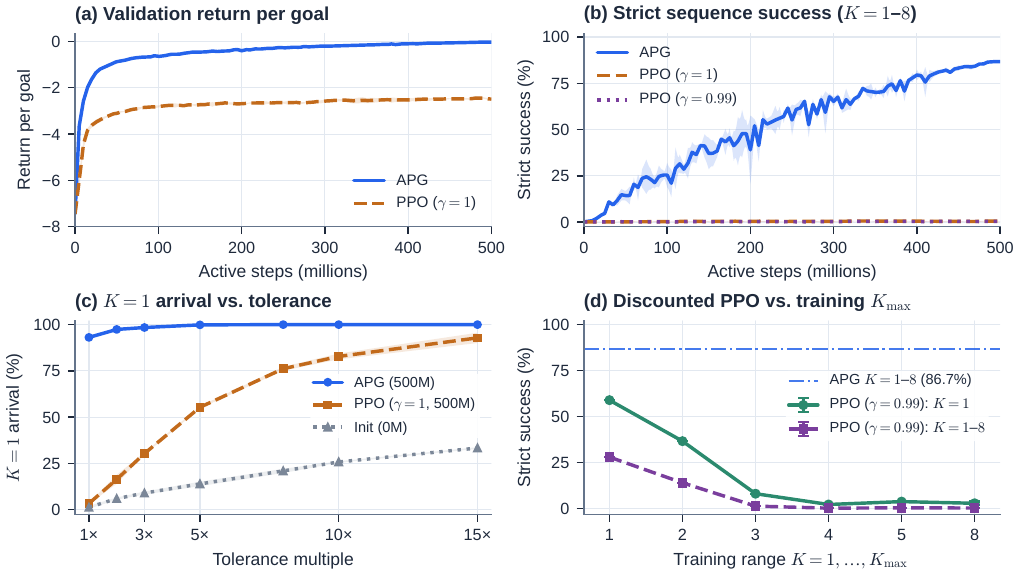}
  \caption{Learning from scratch on Franka FR3 on the 2,048-request validation set (three-seed means $\pm 1$ s.d.; seed 2051 for $K_{\max}\le 5$ in (d)). (a)~Validation return per goal. (b)~Strict success across $K=1\text{--}8$. (c)~Single-goal ($K{=}1$) arrival rate against tolerance multiple. (d)~Discounted PPO trained under increasing sequence-length ceilings $K_{\max}$. APG reaches $86.7\%$ strict success at 500M steps, whereas both PPO variants stay below $0.6\%$.}
  \label{fig:learning-return}
\end{figure}

We first compare full-horizon APG against PPO on Franka FR3 under the exact same actor network, goal sampler, reward function, $30K$ rollout horizon, and 500M-step budget, with PPO adding only a matching Transformer critic and $\tanh$-Gaussian exploration.
Across three random seeds, APG reaches $86.9\%$ strict sequence success across validation-selected checkpoints ($86.7\%$ at the final 500M-step checkpoint; Section~\ref{sec:context-results}, Table~\ref{tab:ablation}), whereas PPO stays below $0.6\%$ (Figure~\ref{fig:learning-return}a,b).

Figure~\ref{fig:learning-return}c,d shows where model-free RL stalls.
Undiscounted PPO ($\gamma=1$) steadily improves return and reaches most single goals when tolerances are relaxed to $5\times$--$15\times$, confirming that random action noise suffices for coarse approach.
Near the $1\times$ arrival boundary, however, sampled gradients are too noisy to guide all active channels inside tolerance simultaneously: almost no $K=1$ rollouts enter $G(c_1)$, leaving subsequent goals unreached ($0.5\%$ overall strict success and $0\%$ at $K=8$; \suppref{Appendix~\ref{app:experiments}}).
Adding discounting ($\gamma=0.99,\lambda=0.95$) enables $59\%$ strict arrival when trained only on isolated goals ($K_{\max}=1$), yet raising the training ceiling causes even $K=1$ arrival to collapse once $K_{\max}\ge 3$ and drops overall success below $0.5\%$ at $K_{\max}=8$ (\suppref{Table~\ref{tab:ppo-g99-horizon}}).
Differentiating the same rewards through FK provides exact per-joint directions across the strict boundary and scales cleanly across multi-goal horizons.

\subsection{Independent Evaluation on NMG-Bench}
\label{sec:nmg-bench}

We next evaluate zero-shot generalization on NMG-Bench, where all methods receive identical starts, goals, masks, and trajectory validators across two suites generated independently of our training sampler (\suppref{Appendix~\ref{app:nmg-bench}}).

\begin{table*}[t]
  \centering
  \caption{Free-space benchmark success (\%). Geom.\ pools all five sequence types, FullPose isolates homogeneous 6-DoF pose sequences, and Timed requires a valid velocity- and acceleration-bounded time parameterization (via TOPPRA on DLS and DLS-JL). Family breakdowns and bootstrap intervals appear in \suppref{Tables~\ref{tab:constraint-results} and~\ref{tab:free-space-intervals}}.}
  \label{tab:main-results}
  \small
  \begin{tabular*}{\textwidth}{@{\extracolsep{\fill}}llrrrrr@{}}
    \toprule
     &  & \multicolumn{3}{c}{In-dist.\ ($K=1$--$8$)} & \multicolumn{2}{c}{Unseen ($K=9$--$12$)} \\
    \cmidrule(lr){3-5}\cmidrule(lr){6-7}
    Robot & Method & Geom.\ $\uparrow$ & Timed $\uparrow$ & FullPose $\uparrow$ & Geom.\ $\uparrow$ & Timed $\uparrow$ \\
    \midrule
    \multirow{6}{*}{Franka} & cuRobo & \textbf{98.9} & \textbf{98.9} & \textbf{100.0} & \textbf{98.6} & \textbf{98.6} \\
     & IK+TOPPRA & 78.9 & 78.9 & 86.0 & 75.0 & 75.0 \\
     & DLS & 93.7 & 93.7 & 77.2 & 93.7 & 93.7 \\
     & DLS-JL & 94.4 & 94.4 & 78.9 & 94.0 & 94.0 \\
     & NMG raw & 98.2 & N/A & 94.1 & 94.9 & N/A \\
     & NMG retimed & 98.2 & 98.2 & 94.2 & 95.0 & 95.0 \\
    \midrule
    \multirow{6}{*}{PiPER} & cuRobo & \textbf{99.7} & \textbf{99.7} & \textbf{100.0} & \textbf{99.7} & \textbf{99.7} \\
     & IK+TOPPRA & 78.9 & 78.9 & 75.8 & 76.7 & 76.7 \\
     & DLS & 97.9 & 97.9 & 92.2 & 97.7 & 97.7 \\
     & DLS-JL & 97.9 & 97.9 & 91.3 & 97.3 & 97.3 \\
     & NMG raw & 98.1 & N/A & 92.0 & 97.3 & N/A \\
     & NMG retimed & 98.1 & 98.1 & 92.1 & 97.3 & 97.3 \\
    \bottomrule
  \end{tabular*}
\end{table*}

\paragraph{Free-space accuracy and length generalization.}
The Free-space suite comprises 8,424 IK-verified requests per robot over $K=1\text{--}12$, spanning four start conditions (nominal, random, near-limit, near-singular), three target spacings, and five sequence types (Table~\ref{tab:main-results}).
On training lengths $K=1\text{--}8$, NMG exceeds $98\%$ geometric success on both arms, approaching cuRobo within about one percentage point and outperforming IK+TOPPRA by nearly $20$ points, while TOPPRA retiming enforces velocity and acceleration limits without loss of accuracy.
Zero-shot on unseen lengths $K=9\text{--}12$, NMG maintains $95.0\%$ on Franka and $97.3\%$ on PiPER (Table~\ref{tab:main-results}).
Benchmark success exceeds our internal validation rates because NMG-Bench targets are verified reachable workspace poses scored on subdivided paths rather than unscreened joint-space random walks.

Comparing against online feedback control isolates the benefit of multi-step rollout training: on Franka FullPose sequences ($K=1\text{--}8$), local Jacobian controllers (\texttt{DLS}, \texttt{DLS-JL}) stall below $79\%$ versus NMG's $94.1\%$, losing coordination near singularities and joint limits where position and orientation updates conflict (\suppref{Appendix~\ref{app:dls-baseline}}).
NMG's remaining errors likewise concentrate on 6-DoF FullPose goals rather than Joint, Position, or Orientation targets (which reach $99.5\text{--}100\%$ with zero Orientation failures and zero joint-limit violations; \suppref{Table~\ref{tab:constraint-results}}).
On paired geometries sharing identical starts and target poses, specifying goals in task space (FullPose) rather than joint space lowers NMG success by $6\text{--}10$ points, whereas cuRobo incurs all of its Free-space failures on Joint and Mixed queries (\suppref{Appendix~\ref{app:constraint-comparison}}).

\begin{table*}[t]
  \centering
  \caption{Atomic benchmark reaching success (\%; 384 sequences per skill, Mean pools 1,920 sequences; controls and domain splits in \suppref{Tables~\ref{tab:atomic-control-results} and~\ref{tab:atomic-domain-results}}).}
  \label{tab:atomic-results}
  \small
  \begin{tabular*}{\textwidth}{@{\extracolsep{\fill}}llrrrrrr@{}}
    \toprule
    Robot & Method & PickUp & Transport & Place & Pour & AxisAlign & Mean \\
    \midrule
    \multirow{6}{*}{Franka} & cuRobo & \textbf{100.0} & 99.5 & \textbf{100.0} & \textbf{99.5} & \textbf{100.0} & \textbf{99.8} \\
     & IK+TOPPRA$^{\dagger}$ & \textbf{100.0} & 99.2 & 99.0 & 90.6 & 98.7 & 97.5 \\
     & DLS & \textbf{100.0} & 99.5 & 99.2 & 78.1 & 99.5 & 95.3 \\
     & DLS-JL & \textbf{100.0} & 99.5 & 99.2 & 96.4 & \textbf{100.0} & 99.0 \\
     & NMG raw & 99.5 & \textbf{99.7} & 99.0 & 54.4 & 89.1 & 88.3 \\
     & NMG retimed & 99.5 & \textbf{99.7} & 99.0 & 54.4 & 89.1 & 88.3 \\
    \midrule
    \multirow{6}{*}{PiPER} & cuRobo & \textbf{100.0} & 82.3 & 94.8 & \textbf{100.0} & 55.2 & 86.5 \\
     & IK+TOPPRA$^{\dagger}$ & 9.9 & 66.7 & 82.6 & 78.1 & 8.3 & 49.1 \\
     & DLS & 75.0 & 92.4 & 97.4 & 88.3 & 18.5 & 74.3 \\
     & DLS-JL & 93.2 & \textbf{96.9} & 98.2 & 89.6 & \textbf{71.9} & 89.9 \\
     & NMG raw & \textbf{100.0} & 94.5 & \textbf{99.2} & 89.3 & 71.1 & 90.8 \\
     & NMG retimed & \textbf{100.0} & 94.8 & \textbf{99.2} & 89.3 & 71.1 & \textbf{90.9} \\
    \bottomrule
  \end{tabular*}
  \par\smallskip
  \begin{minipage}{\textwidth}\footnotesize
    $^{\dagger}$IK+TOPPRA adds Cartesian-line intermediate IK requirements to FullPose requests.
  \end{minipage}
\end{table*}

\paragraph{Manipulation-derived sequences and arm redundancy.}
The Atomic suite evaluates 1,920 3-to-6-stage TCP pose sequences per robot across five manipulation skills and three object-perturbation ranges, scored on kinematic reaching without gripper actuation or contact (Table~\ref{tab:atomic-results}).
On the non-redundant 6-DoF PiPER arm, where 6D poses admit only discrete IK branches with no extra degree of freedom to reconfigure between stages, NMG achieves the highest overall accuracy ($90.9\%$ retimed vs.\ $86.5\%$ for cuRobo and $89.9\%$ for \texttt{DLS-JL}; Table~\ref{tab:atomic-results}).
Every cuRobo failure on Transport, Place, and AxisAlign occurs early at the stage-2 grasp pose, whereas NMG reliably completes the grasp-and-lift prefix and concentrates remaining errors at the final target or $45^{\circ}$ Pour tilt.

On the redundant 7-DoF Franka arm, NMG matches cuRobo and differential IK above $99\%$ on PickUp, Transport, and Place, but trails on Pour and AxisAlign (Table~\ref{tab:atomic-results}).
Diagnostics trace Franka's Pour gap to narrow $\pm 4$\,cm object shifts where TCP position converges within $10$\,mm while wrist orientation stalls near $8^{\circ}$.
Exact online Jacobian updates with joint-limit mobility weighting and clamping redistribution (\texttt{DLS-JL}) escape most of these local minima, and under wider workspace shifts NMG's Pour success rises above $80\%$ (\suppref{Tables~\ref{tab:atomic-control-results} and~\ref{tab:atomic-domain-results}}).

\subsection{Closed-Loop Reactivity and Runtime}
\label{sec:planning-efficiency}

\begin{table*}[t]
  \centering
  \caption{Serial Free-space performance on Franka FullPose $K=8$ on a single NVIDIA RTX PRO 5000 GPU (32 frozen requests, retaining failures; $B=8$ and all families in \suppref{Tables~\ref{tab:performance-b1}--\ref{tab:performance-b32}}). DLS, DLS-JL, and NMG execute as fused \texttt{torch.compile} CUDA-Graph rollouts. $B=1$ reports median/mean call latency and Geom./Timed success (\%); $B=32,64$ report returned-request throughput (including unsuccessful plans) and Geom.\ (\%).}
  \label{tab:efficiency-results}
  \small
  \setlength{\tabcolsep}{4pt}
  \begin{tabular*}{\textwidth}{@{\extracolsep{\fill}}lrrccccc@{}}
    \toprule
     & \multicolumn{3}{c}{$B=1$} & \multicolumn{2}{c}{$B=32$} & \multicolumn{2}{c}{$B=64$} \\
    \cmidrule(lr){2-4}\cmidrule(lr){5-6}\cmidrule(lr){7-8}
    Method & Med.\ (ms) $\downarrow$ & Mean (ms) $\downarrow$ & Geom.\ / Timed $\uparrow$ & req/s $\uparrow$ & Geom.\ $\uparrow$ & req/s $\uparrow$ & Geom.\ $\uparrow$ \\
    \midrule
    cuRobo & 103.84 & 108.19 & \textbf{100.0} / \textbf{100.0} & 129.99 & \textbf{100.0} & 148.31 & \textbf{100.0} \\
    IK+TOPPRA & 19.51 & 26.54 & 81.2 / 81.2 & 159.74 & 78.1 & 146.32 & 71.9 \\
    DLS raw & 13.83 & 26.88 & 65.6 / N/A & \textbf{588.50} & 65.6 & \textbf{1,167.56} & 65.6 \\
    DLS retimed & 23.19 & 39.48 & 65.6 / 65.6 & 387.63 & 65.6 & 610.20 & 65.6 \\
    DLS-JL raw & \textbf{9.26} & 28.12 & 65.6 / N/A & 517.75 & 65.6 & 1,027.71 & 65.6 \\
    DLS-JL retimed & 18.04 & 40.40 & 65.6 / 65.6 & 318.95 & 65.6 & 605.14 & 65.6 \\
    NMG raw & 12.31 & \textbf{17.54} & 93.8 / N/A & 362.42 & 93.8 & 710.15 & 93.8 \\
    NMG retimed & 21.39 & 27.40 & 93.8 / 93.8 & 263.33 & 93.8 & 467.37 & 93.8 \\
    \bottomrule
  \end{tabular*}
\end{table*}

\begin{figure}[t]
  \centering
  \includegraphics[width=0.92\linewidth]{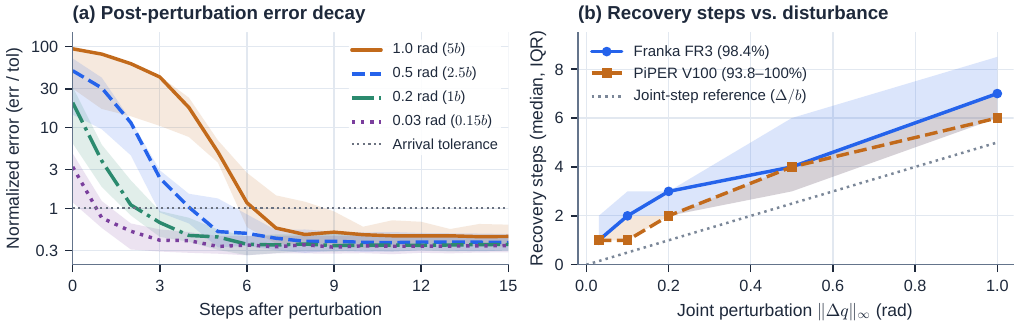}
  \caption{Closed-loop recovery across joint perturbations $\|\Delta q\|_\infty\in[0.03,1.00]$\,rad ($0.15b$ to $5b$; 64 trials per curve across all four goal types and $K\in\{1,2,8,12\}$). (a)~Post-perturbation error normalized by strict tolerance on Franka FR3 (median and IQR; dotted line marks $1.0$). (b)~Median and IQR recovery steps on both arms alongside $\|\Delta q\|_\infty/b$.}
  \label{fig:perturbation-recovery}
\end{figure}

\paragraph{Target holding and disturbance recovery.}
We test closed-loop stability on a 660-request diagnostic suite per robot over $K\in\{1,2,8,12\}$ (\suppref{Appendix~\ref{app:behavior}}).
Both policies solve $100\%$ of solvable requests, maintain strict arrival for 100 post-arrival steps in $96\text{--}100\%$ of unperturbed trials, adapt to mid-flight goal switches in $6\text{--}8$ median steps ($100\%$ success), and report zero false completions on infeasible requests.
Under post-arrival joint impulses up to $1.00$\,rad ($5b$, spiking error up to $94\times$ tolerance; Figure~\ref{fig:perturbation-recovery}, \suppref{Table~\ref{tab:perturbation-sweep}}), NMG recovers and holds in $98.4\%$ of Franka trials across all magnitudes and $\ge 93.8\%$ on PiPER (surpassing \texttt{DLS-JL} at $1.00$\,rad), with median recovery steps scaling linearly with $\|\Delta q\|_\infty/b$.

\paragraph{Runtime and batch scaling.}
We fuse observation construction, $\pi_\theta$, action clipping, FK, and arrival checks into one \texttt{torch.compile} CUDA Graph per batch size to evaluate NMG, \texttt{DLS}, and \texttt{DLS-JL} as compiled GPU kernels alongside cuRobo (Table~\ref{tab:efficiency-results}).
At $B=1$, compiled NMG takes $0.145$\,ms per policy forward pass ($6{,}886$\,steps/s) and $0.304$\,ms per full fused closed-loop step ($3{,}288$\,steps/s), virtually matching analytical \texttt{DLS-JL} ($0.293$\,ms; \suppref{Table~\ref{tab:performance-singlestep}}).
On Franka FullPose $K=8$ rollouts, raw NMG answers single queries ($B=1$) in $12.3$\,ms median, running $8.4\times$ faster than cuRobo ($4.9\times$ faster with TOPPRA retiming), and reaches $4.8\times$ cuRobo's throughput at $B=64$.
Although \texttt{DLS-JL} has slightly lower per-step cost and median latency, its frequent FullPose stalls exhaust the 240-step cap, leaving NMG faster in mean single-query latency ($17.5$ vs.\ $28.1$\,ms; Table~\ref{tab:efficiency-results}).

\begin{table*}[t]
  \centering
  \caption{Upcoming-goal ablation at 500M active steps (3-seed mean $\pm$ s.d., validation-selected checkpoints). Success (\%) is strict ordered arrival across $K=1\text{--}8$. Shared steps compare $K=4\text{--}8$ sequences solved by both policies within each seed; Norm.\ steps divides trajectory length by the $30K$ horizon, assigning failures $1.0$ (lower is better).}
  \label{tab:ablation}
  \small
  \begin{tabular*}{\textwidth}{@{\extracolsep{\fill}}lrrrr@{}}
    \toprule
    Condition & Success (\%) $\uparrow$ & $K=8$ (\%) $\uparrow$ & Shared steps $\downarrow$ & Norm.\ steps $\downarrow$ \\
    \midrule
    Current-only & $\mathbf{86.93 \pm 0.66}$ & $\mathbf{80.60 \pm 0.45}$ & $43.59 \pm 1.75$ & $\mathbf{0.356 \pm 0.008}$ \\
    Gated future & $77.91 \pm 2.48$ & $68.36 \pm 2.73$ & $43.94 \pm 0.20$ & $0.423 \pm 0.019$ \\
    \bottomrule
  \end{tabular*}
\end{table*}

\subsection{Ablation on Upcoming-Goal Lookahead}
\label{sec:context-results}

\begin{figure}[t]
  \centering
  \includegraphics[width=0.92\linewidth]{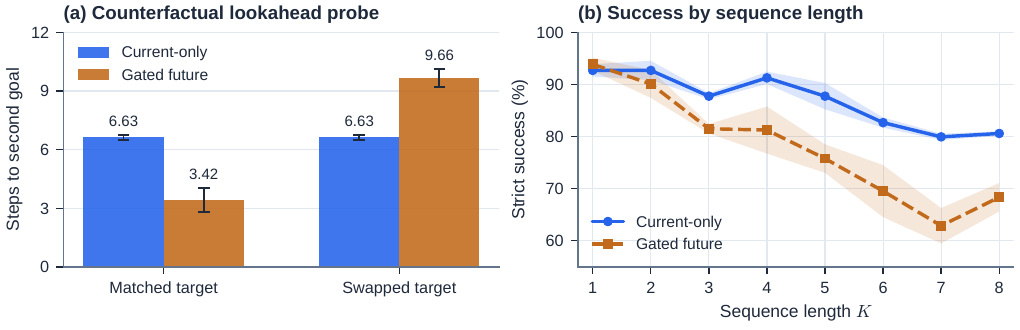}
  \caption{Upcoming-goal ablation on Franka FR3 (three-seed means $\pm 1$ s.d.). (a)~Second-stage completion steps on counterfactual pairs sharing a redundant first goal (matched vs.\ swapped second goal). (b)~Strict success by sequence length $K$. Conditioning on upcoming goals teaches posture anticipation but slows long-horizon convergence.}
  \label{fig:context-tradeoff}
\end{figure}

Finally, we compare our default $O(1)$ active-goal policy against the $O(K)$ upcoming-goal lookahead variant of Equation~\ref{eq:policy-head} across three Franka seeds under identical APG rollouts, rewards, and shared-weight initialization (Table~\ref{tab:ablation}, Figure~\ref{fig:context-tradeoff}).
Because many postures satisfy a Position or Orientation goal, observing upcoming goals $c_{>i_t}$ could in principle guide the arm to an arrival posture at $c_{i_t}$ that shortens later stages.

Conditioning on upcoming goals lowers overall validation strict success from $86.9\%$ to $77.9\%$ (Table~\ref{tab:ablation}): both models match at $K=1$ where no future slots exist, the gap widens with sequence length $K$ (Figure~\ref{fig:context-tradeoff}b), and mutually solved sequences take virtually identical step counts.

A counterfactual two-stage probe confirms that gated lookahead nevertheless learns genuine posture anticipation (Figure~\ref{fig:context-tradeoff}a; \suppref{Appendix~\ref{app:context-details}}).
When two requests share $q_0$ and a redundant Position or Orientation goal $c_1$ before distinct Joint targets $c_2$, the lookahead policy chooses arrival postures at $c_1$ separated by $2.2$\,rad ($L_2$); replaying our current-only policy from those mutually feasible arrival postures finishes the intended $c_2$ in $3.4$ steps versus $6.6$ from blind arrivals ($9.7$ if $c_2$ is swapped).
In obstacle-free space, however, almost any valid arrival posture at $c_1$ remains unblocked toward $c_2$, so exposing $c_{>i_t}$ enlarges the observation space and slows multi-goal convergence without reducing shared execution steps; we therefore adopt the $O(1)$ current-only policy.

\section{Limitations}
\label{sec:limitations}

First, NMG models kinematics only: it enforces joint and step bounds without obstacles, self-collision, gripper motion, or contact forces, and relies on post-hoc TOPPRA retiming for velocity and acceleration limits.
Smooth collision penalties as well as joint velocity/acceleration states and differentiable dynamic limits can be incorporated directly into the same APG rollout to enable obstacle-aware, natively time-certified closed-loop control, whereas real-robot tracking delays and cross-robot transfer remain to be tested beyond our single-robot simulation policies.
Second, without online verification or a planner fallback, NMG has no completeness guarantee, leaves accuracy gaps on FullPose goals and narrow wrist-rotation tasks such as Franka Pour, and incurs a latency tail when failed rollouts exhaust the $30K$-step budget.

\section{Conclusion}
\label{sec:conclusion}

We presented Neural Motion Generator (NMG), a closed-loop multi-goal motion policy trained from random initialization using only a robot's kinematic model.
Reversing task generation through discarded joint-space random walks supplies guaranteed-solvable goal sequences without an external planner, while full-horizon analytic policy gradients (APG) differentiate rollout costs end-to-end through forward kinematics and joint limits to satisfy strict arrival tolerances where model-free RL stalls.
Conditioning a normalize-then-mask Transformer only on the current arm state and active goal keeps per-step compute constant regardless of sequence length.
Evaluated zero-shot across 7-DoF Franka FR3 and 6-DoF PiPER V100 arms, NMG matches GPU trajectory optimization within one percentage point on free-space sequences at $0.30$\,ms per control step, generalizes to longer unseen sequences, recovers online from large joint disturbances, matches baselines on 7-DoF pick-and-place motions, and outperforms them overall on the non-redundant 6-DoF arm.

In this work, we focused on kinematic reaching in free space to isolate demonstration-free multi-goal learning, leaving environmental obstacles, native velocity and acceleration bounds, contact dynamics, and fine precision on narrow 7-DoF wrist rotations as current limitations.
Extending full-horizon differentiable rollouts to obstacle-aware, kinodynamically bounded control, closing remaining pose-precision gaps, and validating closed-loop execution on physical robot hardware are key directions for future work.

\bibliography{references}
\clearpage
\appendix
This appendix follows the structure of the main paper:
\ifstandalonesupplement Section\else Appendix\fi~\ref{app:method} provides full equations and specifications for the policy network, goal-sequence sampler, and APG gradient recursion;
\ifstandalonesupplement Section\else Appendix\fi~\ref{app:nmg-bench} details the training recipes, NMG-Bench suites, trajectory validators, and baseline implementations; and
\ifstandalonesupplement Section\else Appendix\fi~\ref{app:experiments} presents extended learning diagnostics, benchmark breakdowns, reactivity sweeps, runtime tables, and lookahead probe results.

\section{Method Details}
\label{app:method}

\subsection{Policy Network Details}
\label{app:policy-representation}

Let $q_t\in\mathbb{R}^n$ be the joint configuration of the \supplementterm{Neural Motion Generator}{NMG} rollout at step $t$, $i_t\in\{1,\ldots,K\}$ the active goal index during execution, $(p_t,q_t^{\mathrm{rot}})$ the current \supplementterm{tool center point}{TCP} 3D position and unit quaternion for $R_t$ from \supplementterm{forward kinematics}{FK}, and $M=12$ the sequence slot capacity ($K\le M$).

\paragraph{Per-slot goal features.}
Each goal $c_i$ carries a binary mask $m_i=(m_{p,i},m_{R,i},m_{q,i})$ indicating whether position, orientation, and joint channels are active: $(1,0,0)$ for Position, $(0,1,0)$ for Orientation, $(1,1,0)$ for FullPose, and $(0,0,1)$ for Joint.
Each slot stacks target values $y_i=[p_i^\star;\,q_i^{\mathrm{rot},\star};\,q_i^\star]\in\mathbb{R}^{n+7}$ with current relative errors
\begin{equation}
  \delta_{t,i}=\bigl[\,p_i^\star-p_t;\;\kappa\bigl(q_i^{\mathrm{rot},\star}\otimes (q_t^{\mathrm{rot}})^{-1}\bigr);\;q_i^\star-q_t\,\bigr]\in\mathbb{R}^{n+7},
\end{equation}
where positions are in the robot base frame, quaternions use $(x,y,\allowbreak z,w)$ order, $\otimes$ is quaternion multiplication, and $\kappa(\cdot)$ flips the sign of current, target, and relative quaternions when needed so the first nonzero entry in $(w,x,y,z)$ order is positive.
Unused position and joint entries are filled with $0$, and unused quaternion entries are filled with $(0,0,0,1)$.

Let $\bar{m}_i$ repeat $m_{p,i}$, $m_{R,i}$, and $m_{q,i}$ across the corresponding channels of $[y_i;\,\delta_{t,i}]$, and let $\nu_i=\mathbf{1}[i\le K]$ mark valid slots.
Running per-coordinate standardization $\operatorname{norm}(\cdot)$ pools mean and variance across slots using only valid entries whose mask requires each field; relative joint errors $q_i^\star-q_t$, masks, and binary flags are left unnormalized.
Running statistics stay fixed within each rollout, and multiplying by $\bar{m}_i$ \emph{after} $\operatorname{norm}(\cdot)$ sets all unused channels to exact zero:
\[
  \begin{aligned}
    \hat{z}_{t,i} &= \bar{m}_i\odot\operatorname{norm}\!\left([\,y_i;\;\delta_{t,i}\,]\right),\\
    \phi_{t,i} &= \bigl[\,\hat{z}_{t,i};\;m_i;\;\mathbf{1}[i=i_t];\;\nu_i\,\bigr]\in\mathbb{R}^{2n+19}.
  \end{aligned}
\]

\paragraph{Four-token input and action head.}
At every step, target values stay fixed while $(q_t,p_t,q_t^{\mathrm{rot}})$ and $\delta_{t,i}$ are updated from the current state.
The Transformer encoder reads four 256-dimensional tokens, each summed with a learned role embedding:
\begin{enumerate}
  \item \textbf{Action query}: a learned parameter vector independent of $o_t$.
  \item \textbf{State token}: a linear projection of standardized $[q_t;\,\allowbreak p_t;\,\allowbreak q_t^{\mathrm{rot}};\,\allowbreak u_{t-1}]\in\mathbb{R}^{2n+7}$ (with $u_{-1}=0$).
  \item \textbf{Active-goal token}: a dedicated linear projection of $[\hat{z}_{t,i_t};\,\allowbreak m_{i_t};\,\allowbreak(i_t-1)/\max(M-1,1)]\in\mathbb{R}^{2n+18}$.
  \item \textbf{Active-slot token}: a shared per-slot linear projection of $\phi_{t,i_t}$, plus learned embeddings for slot index $i_t$ and goal type.
\end{enumerate}
Concatenating the Transformer outputs at the action-query and active-goal positions gives $h_t\in\mathbb{R}^{512}$, which the actor MLP and $\tanh$ output layer map to $u_t=\pi_\theta(o_t)\in(-1,1)^n$, commanding joint increment $b\odot u_t$ before clipping to $[q^-,q^+]$.

\paragraph{Layer sizes.}
Both Franka ($n=7$) and PiPER ($n=6$) use two Transformer encoder layers of width $256$, eight attention heads, feedforward width $1{,}024$, GELU activations, post-LayerNorm, and zero dropout.
The actor MLP applies LayerNorm to $h_t\in\mathbb{R}^{512}$, a $256$-unit linear layer with $\tanh$ activation, and an $n$-unit output layer.
In \supplementterm{proximal policy optimization}{PPO}, a separate critic uses the same four-token Transformer encoder and maps its action-query output through LayerNorm, a $256$-unit $\tanh$ layer, and a scalar value head.

\subsection{Goal Sequence Sampler}
\label{app:sampler}

\paragraph{Goal-type composition.}
Given sequence length $K$, we draw how many distinct goal types appear uniformly from $\{1,\ldots,\min(4,K)\}$ and choose that many types uniformly without replacement from Position, Orientation, FullPose, and Joint.
Each chosen type appears at least once, the remaining slots are filled uniformly from that subset, and the $K$ slots are randomly permuted.
Under this rule, a sequence is single-type with probability $1/\min(4,K)$, rather than $4^{1-K}$ under independent uniform draws at each slot.

\paragraph{Joint-space proposals.}
For $n$ controlled joints with limits $q^-,q^+\in\mathbb{R}^n$, define the shrunk joint range $\mathcal{Q}_{\mathrm{in}}=[q^{\mathrm{in},-},q^{\mathrm{in},+}]$, where $q_j^{\mathrm{in},-}=q_j^-+\delta_{\mathrm{in}}$, $q_j^{\mathrm{in},+}=q_j^+-\delta_{\mathrm{in}}$, and $\Delta q_j^{\mathrm{in}}=q_j^{\mathrm{in},+}-q_j^{\mathrm{in},-}>0$.
Let $b=(b_1,\ldots,b_n)\in(0,\infty)^n$ be the per-step joint bounds and integer $N\ge 1$ the steps budgeted per goal ($H=KN$).
Starting from $q_0^{\mathrm{w}}=q_0\in\mathcal{Q}_{\mathrm{in}}$, each proposal draws an active joint count $n_{\mathrm{act}}$ uniformly from $\{1,\ldots,n\}$, chooses a uniform subset $S\subseteq\{1,\ldots,n\}$ of size $n_{\mathrm{act}}$, draws independent $\zeta_j\sim\mathcal{N}(0,1)$, sets $\tilde{s}_j=\mathbf{1}[j\in S]\zeta_j$, and normalizes $s_i=\tilde{s}/\max(\|\tilde{s}\|_\infty,10^{-8})$ so $\|s_i\|_\infty\le 1$.
From the preceding witness $q_{i-1}^{\mathrm{w}}$, the candidate configuration $\widetilde{q}_i$ is
\begin{equation}
  \begin{aligned}
    \rho_i &= (1+N)^{\xi_i}-1, \qquad \xi_i\sim\operatorname{Unif}(0,1),\\
    \widetilde{q}_i &= \operatorname{reflect}\!\left(q_{i-1}^{\mathrm{w}}+\rho_i\,(b\odot s_i)\right),
  \end{aligned}
  \label{eq:app-sampler-proposal}
\end{equation}
where coordinatewise reflection into $\mathcal{Q}_{\mathrm{in}}$ maps any scalar $x_j\in\mathbb{R}$ via
\begin{equation}
  \begin{aligned}
    \gamma_j(x_j) &= (x_j-q_j^{\mathrm{in},-})\bmod\bigl(2\Delta q_j^{\mathrm{in}}\bigr),\\
    \operatorname{reflect}_j(x_j) &= q_j^{\mathrm{in},-}+\min\!\left\{\gamma_j(x_j),\,2\Delta q_j^{\mathrm{in}}-\gamma_j(x_j)\right\}.
  \end{aligned}
  \label{eq:app-sampler-reflection}
\end{equation}

\paragraph{Goal extraction and rejection.}
From $\widetilde{q}_i$ and its FK TCP pose $(p(\widetilde{q}_i),\allowbreak R(\widetilde{q}_i))$, the candidate goal $\widetilde{c}_i=\operatorname{Goal}(m_i,\allowbreak\widetilde{q}_i,\allowbreak p(\widetilde{q}_i),\allowbreak R(\widetilde{q}_i))$ keeps $q_i^\star=\widetilde{q}_i$ for a Joint goal and keeps the active Cartesian targets $(p_i^\star,R_i^\star)$ otherwise.
\ifstandalonesupplement The arrival set $G(c)$ checks\else Recall from Equation~\ref{eq:arrival-set} that the arrival set $G(c)$ checks\fi\ $\|q-q^\star\|_\infty\le\epsilon_q$, $\|p(q)-p^\star\|_2\le\epsilon_p$, and $\angle(R(q)^{\top}R^\star)\le\epsilon_R$ on the active channels of $m_i$.
A candidate $\widetilde{c}_i$ is accepted only if $(p(\widetilde{q}_i),R(\widetilde{q}_i))$ is finite and $q_{i-1}^{\mathrm{w}}\notin G(\widetilde{c}_i)$, so the previous witness does not already satisfy the new goal.
Algorithm~\ref{alg:sampler} gives one request draw; all proposal and FK calculations use 32-bit floating point with the settings in Table~\ref{tab:sampler-settings}.

\begin{algorithm}[t]
  \caption{Joint-witness goal sampling}
  \label{alg:sampler}
  \begin{algorithmic}[1]
    \Require $K,N,\mathcal{Q}_{\mathrm{in}},b,R_{\max}$, FK, tolerances $(\epsilon_p,\epsilon_R,\epsilon_q)$
    \State $q_0\gets$ next scrambled Sobol point in $\mathcal{Q}_{\mathrm{in}}$
    \State Sample goal-mask sequence $(m_1,\ldots,m_K)$
    \State $q_0^{\mathrm{w}}\gets q_0$
    \For{$i=1,\ldots,K$}
      \State $\mathrm{accepted}\gets\mathrm{false}$
      \For{$n_{\mathrm{try}}=1,\ldots,R_{\max}$}
        \State Sample $\rho_i,s_i$ and compute $\widetilde{q}_i$ via Equations~\ref{eq:app-sampler-proposal}--\ref{eq:app-sampler-reflection}
        \State $(p_i,R_i)\gets\operatorname{FK}(\widetilde{q}_i)$
        \State $\widetilde{c}_i\gets\operatorname{Goal}(m_i,\widetilde{q}_i,p_i,R_i)$
        \If{$(p_i,R_i)$ finite and $q_{i-1}^{\mathrm{w}}\notin G(\widetilde{c}_i)$}
          \State $(q_i^{\mathrm{w}},c_i)\gets(\widetilde{q}_i,\widetilde{c}_i)$
          \State $\mathrm{accepted}\gets\mathrm{true}$; \textbf{break}
        \EndIf
      \EndFor
      \If{not $\mathrm{accepted}$}
        \State \textbf{raise} sampling failure
      \EndIf
    \EndFor
    \State \Return $\bigl(q_0,(c_1,\ldots,c_K),H=KN\bigr)$
  \end{algorithmic}
\end{algorithm}

\begin{table}[t]
  \centering
  \caption{Training sampler parameters shared by Franka FR3 and PiPER V100.}
  \label{tab:sampler-settings}
  \small
  \begin{tabular}{@{}lr@{}}
    \toprule
    Quantity & Value \\
    \midrule
    Training sequence lengths $K$ & $1,\ldots,8$ \\
    Budgeted steps per goal $N$ & $30$ \\
    Joint-limit margin $\delta_{\mathrm{in}}$ & $0.05\,\mathrm{rad}$ \\
    Per-step joint-increment bound $b_j$ & $0.2\,\mathrm{rad/step}$ \\
    Strict joint tolerance $\epsilon_q$ & $0.01\,\mathrm{rad}$ \\
    Strict position tolerance $\epsilon_p$ & $0.01\,\mathrm{m}$ \\
    Strict orientation tolerance $\epsilon_R$ & $0.1\,\mathrm{rad}$ \\
    Proposal retry limit $R_{\max}$ & $64$ \\
    \bottomrule
  \end{tabular}
\end{table}

\paragraph{Proposition 1 (Kinematic solvability of sampled requests).}
\emph{Given integer budgets $K,N\ge 1$, shrunk joint limits $\mathcal{Q}_{\mathrm{in}}\subset\mathcal{Q}$ ($\Delta q^{\mathrm{in}}>0$), per-step increment bound $b\in(0,\infty)^n$, and tolerances $(\epsilon_p,\epsilon_R,\epsilon_q)>0$, assume Algorithm~\ref{alg:sampler} terminates in exact arithmetic and returns $\bigl(q_0,\allowbreak (c_1,\ldots,c_K),\allowbreak H=KN\bigr)$. Then there exists a joint trajectory $(\hat{q}_0,\ldots,\hat{q}_T)$ with $\hat{q}_0=q_0$ and $T\le H$ such that $\hat{q}_t\in\mathcal{Q}$ for all $t$, $|\hat{q}_{t+1,j}-\hat{q}_{t,j}|\le b_j$ for all $t<T$ and $j\in\{1,\ldots,n\}$, and $\hat{q}_{t_i}\in G(c_i)$ at strictly increasing steps $1\le t_1<\cdots<t_K\le T$.}

\paragraph{Proof.}
Each scalar reflection map $\operatorname{reflect}_j$ in Equation~\ref{eq:app-sampler-reflection} is continuous and piecewise linear with slope $\pm 1$ (hence $1$-Lipschitz) and leaves every point in $[q_j^{\mathrm{in},-},q_j^{\mathrm{in},+}]$ fixed.
Because $q_{i-1}^{\mathrm{w}}\in\mathcal{Q}_{\mathrm{in}}$, $\rho_i\in[0,N]$, and $\|s_i\|_\infty\le 1$,
\begin{equation}
  \begin{aligned}
    \bigl|q_{i,j}^{\mathrm{w}}-q_{i-1,j}^{\mathrm{w}}\bigr|
    &= \bigl|\operatorname{reflect}_j\bigl(q_{i-1,j}^{\mathrm{w}}+\rho_i b_j s_{i,j}\bigr)-\operatorname{reflect}_j\bigl(q_{i-1,j}^{\mathrm{w}}\bigr)\bigr|\\
    &\le \rho_i b_j |s_{i,j}| \le N b_j.
  \end{aligned}
  \label{eq:app-sampler-bound}
\end{equation}
For $i=1,\ldots,K$ and $k=0,\ldots,N$, define the piecewise-linear joint path
\begin{equation}
  \hat{q}_{(i-1)N+k}=\left(1-\frac{k}{N}\right)q_{i-1}^{\mathrm{w}}+\frac{k}{N}\,q_i^{\mathrm{w}}.
  \label{eq:app-sampler-interpolation}
\end{equation}
Convexity of $\mathcal{Q}_{\mathrm{in}}\subset\mathcal{Q}$ gives $\hat{q}_t\in\mathcal{Q}$ for all $t\in\{0,\ldots,KN\}$, Equation~\ref{eq:app-sampler-bound} gives $|\hat{q}_{t+1,j}-\hat{q}_{t,j}|=|q_{i,j}^{\mathrm{w}}-q_{i-1,j}^{\mathrm{w}}|/N\le b_j$, and goal extraction gives $\hat{q}_{iN}=q_i^{\mathrm{w}}\in G(c_i)$ for $i=1,\ldots,K$.
Under single-goal-per-step advancement from $i_0=1$ (with $q_0^{\mathrm{w}}\notin G(c_1)$), induction on $i$ shows $i_{iN}\ge i+1$: if $i_{iN}\le i$, then $i_{(i-1)N}\le i$, and since $i_t$ can advance at most once per step while $\hat{q}_{iN}\in G(c_i)$, $i_t$ must reach at least $i+1$ by step $iN$, a contradiction.
Hence $i_{KN}=K+1$, so $(\hat{q}_0,\ldots,\hat{q}_T)$ completes all $K$ goals in strict order at some $T\le KN=H$.\hfill$\square$

The policy is free to follow a different trajectory and visit different postures in $G(c_i)$; for Position or Orientation goals, however, a poor arrival posture can leave later goals unreachable within the remaining budget, and this guarantee covers kinematic step and joint limits only (not obstacles or velocity and acceleration limits).

\paragraph{Step-scale distribution.}
Before reflection and rejection, $\rho_i\in[0,N]$ has density and cumulative distribution
\begin{equation}
  \begin{aligned}
    p_\rho(x) &= \frac{1}{(1+x)\log(1+N)},\\
    F_\rho(x) &= \frac{\log(1+x)}{\log(1+N)},
  \end{aligned}
  \label{eq:app-sampler-distribution}
\end{equation}
for $0\le x\le N$; solving $F_\rho(x)=0.5$ gives a median step scale of $\sqrt{1+N}-1$, or $\sqrt{31}-1\approx 4.57$ control steps at $N=30$.
\subsection{Training Objective and Gradient Recursion}
\label{app:apg-objective}

At active step $t$, the step cost $\ell(q_{t+1},c_{i_t})$\ifstandalonesupplement\else\ in Equation~\ref{eq:apg-objective}\fi\ scores the goal $c_{i_t}$ active at the start of step $t$ for \supplementterm{analytic policy gradients}{APG}, before $i_t$ advances.
To keep derivatives smooth at zero error, $\ell$ uses smoothed errors written with a tilde ($\tilde{e}_q,\tilde{e}_p,\tilde{e}_z^2,\tilde{e}_R,\tilde{e}_c$), whereas strict arrival $G(c_i)$ always checks the exact errors against $(\epsilon_p,\epsilon_R,\epsilon_q)$\ifstandalonesupplement\else\ in Equation~\ref{eq:arrival-set}\fi.

\paragraph{Joint goals.}
For a Joint goal with target $q^\star$, let $\tilde{e}_q=\|q-q^\star\|_2$ be the $L_2$ joint distance.
The cost sums a linear pull with coarse and fine exponential terms:
\begin{equation}
  \begin{aligned}
    \ell_q(q,q^\star)
    &= w_q\tilde{e}_q
      + \alpha_q\bigl(1-\exp(-\tilde{e}_q^2/\sigma_q^2)\bigr)\\
    &\quad + \alpha_{q,\mathrm{prec}}\bigl(1-\exp(-\tilde{e}_q^2/\sigma_{q,\mathrm{prec}}^2)\bigr).
  \end{aligned}
  \label{eq:apg-joint-penalty}
\end{equation}
Using the $L_2$ norm $\tilde{e}_q$ pulls all joints smoothly during training, while arrival checks the per-joint bound $\|q-q^\star\|_\infty\le\epsilon_q$.

\paragraph{Cartesian goals.}
For Position, Orientation, and FullPose goals, let $(p,q^{\mathrm{rot}})$ and $(p^\star,q^{\mathrm{rot},\star})$ be the current and target TCP positions and unit quaternions.
Define the smoothed position error, sign-invariant squared chordal quaternion error, and smoothed angular error:
\begin{equation}
  \begin{aligned}
    \tilde{e}_p &= \sqrt{\|p-p^\star\|_2^2+\eta_p},\\
    \tilde{e}_z^2 &= \min\!\left\{\|q^{\mathrm{rot}}-q^{\mathrm{rot},\star}\|_2^2,\,\|q^{\mathrm{rot}}+q^{\mathrm{rot},\star}\|_2^2\right\},\\
    \tilde{e}_R &= 2\Bigl(\sqrt{\tilde{e}_z^2+\eta_R}-\sqrt{\eta_R}\Bigr),
  \end{aligned}
  \label{eq:apg-cartesian-errors}
\end{equation}
with $\eta_p=10^{-8}\,\mathrm{m}^2$ and $\eta_R=10^{-8}$ avoiding singular square-root derivatives at zero error.
Because $\tilde{e}_z^2$ is quadratic in the rotation angle near alignment, its gradient vanishes near the goal; adding $\tilde{e}_R$ keeps a non-vanishing angular gradient right up to the $0.1$\,rad tolerance.
To couple position and orientation on FullPose goals, we also compute the worst active normalized error:
\begin{equation}
  \tilde{e}_c=\max\!\left\{m_p\frac{\tilde{e}_p}{\epsilon_p},\;m_R\frac{\tilde{e}_R}{\epsilon_R}\right\}.
  \label{eq:apg-constraint-error}
\end{equation}
The position, orientation, and combined Cartesian costs are
\begin{equation}
  \begin{aligned}
    \ell_p &= w_p\tilde{e}_p+\alpha_p\bigl(1-\exp(-\tilde{e}_p^2/\sigma_p^2)\bigr),\\
    \ell_R &= w_R\tilde{e}_z^2+w_{R,\mathrm{prec}}\tilde{e}_R+w_R\bigl(1-\exp(-\tilde{e}_z^4/\sigma_R^2)\bigr),\\
    \ell_{\mathrm{cart}} &= m_p\ell_p+m_R\ell_R+w_c\tilde{e}_c.
  \end{aligned}
  \label{eq:apg-cartesian-penalty}
\end{equation}
Each exponential term equals zero at coincidence rather than adding a positive per-step constant, avoiding any incentive to stall before arrival.
Table~\ref{tab:reward-weights} lists all weights, scales, and tolerances, shared identically by Franka FR3 and PiPER V100.
Strict Cartesian arrival checks $\|p-p^\star\|_2\le\epsilon_p$ and $2\arccos|(q^{\mathrm{rot}})^{\top}q^{\mathrm{rot},\star}|\le\epsilon_R$ directly.

\begin{table*}[t]
  \centering
  \caption{Reward weights, shaping scales, and strict arrival tolerances shared by Franka FR3 and PiPER V100.}
  \label{tab:reward-weights}
  \small
  \begin{tabular}{@{}llr@{}}
    \toprule
    Group & Parameter & Value \\
    \midrule
    \multirow{6}{*}{Joint} & Linear weight $w_q$ & $0.1$ \\
     & Coarse peak $\alpha_q$ & $0.2$ \\
     & Coarse scale $\sigma_q^2$ & $0.7\,\mathrm{rad}^2$ \\
     & Precision peak $\alpha_{q,\mathrm{prec}}$ & $0.1$ \\
     & Precision scale $\sigma_{q,\mathrm{prec}}^2$ & $0.01\,\mathrm{rad}^2$ \\
     & Strict arrival tolerance $\epsilon_q$ & $0.01\,\mathrm{rad}$ \\
    \midrule
    \multirow{10}{*}{Cartesian} & Linear position weight $w_p$ & $0.0$ \\
     & Position peak $\alpha_p$ & $0.1$ \\
     & Position scale $\sigma_p^2$ & $0.02\,\mathrm{m}^2$ \\
     & Orientation weight $w_R$ & $0.1$ \\
     & Orientation precision weight $w_{R,\mathrm{prec}}$ & $0.02$ \\
     & Orientation scale $\sigma_R^2$ & $0.18$ \\
     & Worst-component weight $w_c$ & $0.002$ \\
     & Smoothing constants $\eta_p,\,\eta_R$ & $10^{-8}\,\mathrm{m}^2,\,10^{-8}$ \\
     & Strict position tolerance $\epsilon_p$ & $0.01\,\mathrm{m}$ \\
     & Strict orientation tolerance $\epsilon_R$ & $0.1\,\mathrm{rad}$ \\
    \midrule
    Arrival & Discrete arrival bonus $\beta$ & $1.0$ \\
    \bottomrule
  \end{tabular}
\end{table*}

\paragraph{Closed-loop gradient recursion.}
Because $o_t$ includes the previous action $u_{t-1}$ (with $u_{-1}=0$), let $x_t=(q_t,u_{t-1})$ be the differentiable rollout state.
With fixed request $(q_0,C,H)$, frozen normalizer statistics, and realized indices $i_t$, write $u_t=\pi_\theta(o_t)$ as a function of $(x_t,\theta)$ and write the step update as $x_{t+1}=F(x_t,u_t)=\bigl(\operatorname{clip}(q_t+b\odot u_t,q^-,q^+),\,u_t\bigr)$.
In compact Jacobian notation\ifstandalonesupplement\else\ for Equation~\ref{eq:apg-grad}\fi, the state sensitivity $D_t=dx_t/d\theta$ along an active rollout ($t<T$) satisfies, almost everywhere,
\begin{equation}
  D_{t+1}=(F_x+F_u J_x)D_t+F_u J_\theta,\qquad D_0=0,
  \label{eq:apg-feedback-gradient}
\end{equation}
where $F_x=\partial F/\partial x_t$, $F_u=\partial F/\partial u_t$, $J_x=\partial u_t/\partial x_t$, and $J_\theta=\partial u_t/\partial\theta$ are the local Jacobians at step $t$.
Here $F_x$ carries the direct state update (identity on unclipped joints, zero on clipped joints), while $F_u J_x D_t$ captures closed-loop state feedback through later observations.
Because policy feedback $F_u J_x$ can amplify gradients even though $F_x$ is non-expansive, we clip global gradient norms during training (\ifstandalonesupplement Section\else Appendix\fi~\ref{app:reproducibility}).
The sensitivity $D_t$ is never detached when $i_t$ advances to $i_{t+1}$, so costs on goal $c_{i+1}$ flow back into the arrival posture chosen at $c_i$.
Automatic differentiation uses standard subderivatives at $\operatorname{clip}$, $\min$, and $\max$ while holding discrete arrival and termination switches fixed; thus the discrete bonus $\beta$ contributes zero gradient to APG.

\clearpage
\section{Experimental Setup and NMG-Bench Protocol}
\label{app:nmg-bench}

\subsection{Training Recipes and Hyperparameters}
\label{app:reproducibility}

All Franka FR3 (Robotiq 2F-140) comparisons share the same actor architecture, goal sampler ($K=1,\ldots,8$, $N=30$, slot capacity $12$), observation normalizer, reward weights, 512 parallel environments, and 500M active-step budget across random seeds 2051--2053, without per-run hyperparameter retuning (Table~\ref{tab:reproduction-manifest}).
At evaluation time, both APG and PPO run $u_t=\pi_\theta(o_t)$ deterministically.
During training, APG rolls out deterministic actions and updates once per rollout with a linearly decaying learning rate, skipping updates whose gradients are nonfinite or exceed an unclipped $L_2$ norm of $10^4$ while still counting those environment steps.
PPO instead treats the pre-$\tanh$ actor output as the mean of a $\tanh$-transformed diagonal Gaussian with exact squashed log-probabilities, updating for up to four epochs of four minibatches (chunked at 2,048 transitions, with normalized active advantages, clipped value loss, and approximate-KL early stopping at $0.01$).
PPO's learning rate ($5\times 10^{-5}$) and exploration scale come from an initial eight-configuration, 50M-step Franka screen in which every tested configuration remained below $0.5\%$ strict success ($0\%$ on $K=8$).

\begin{table}[ht]
  \centering
  \caption{Franka training recipes for the 500M comparison.}
  \label{tab:reproduction-manifest}
  \small
  \begin{tabular}{@{}lll@{}}
    \toprule
    Setting & APG & PPO \\
    \midrule
    Initial learning rate & $2.5\times10^{-4}$ & $5\times10^{-5}$ \\
    Learning-rate schedule & Linear decay & Constant \\
    Gradient L2 clipping & $0.5$ & $5.0$ \\
    Discount $\gamma$ & $1$ & $1$ \\
    GAE $\lambda$ & --- & $1$ \\
    Surrogate clipping & --- & $0.2$ \\
    Value-loss coefficient & --- & $0.5$ \\
    Entropy coefficient & --- & $0.001$ \\
    Initial latent log std. & --- & $-1$ \\
    Epochs / minibatches & --- & $4$ / $4$ \\
    Training actor execution & Compiled & Eager \\
    \bottomrule
  \end{tabular}
\end{table}

The 6-DoF PiPER V100 policy uses the exact same Transformer architecture (with $n=6$ outputs), goal sampler, observation normalizer, reward weights (Table~\ref{tab:reward-weights}), and APG schedule as Franka, trained at seed 2051.
Validation runs every 5M active steps on each robot's frozen 2,048-request validation set ($256$ requests per $K\in\{1,\ldots,8\}$, seed 1), ranking checkpoints lexicographically by $K=8$, worst-$K$, and mean $K=1\text{--}8$ strict success (earlier checkpoints break ties; return and external benchmarks are never used).
All runs execute on a single NVIDIA RTX PRO 5000 (72\,GB) GPU with Python 3.12, PyTorch 2.11, CUDA 12.8, Newton 1.7, Warp 1.17, and headless EmbodiChain; recorded wall times cover completed training runs excluding validation.

\subsection{NMG-Bench Suites and Trajectory Validation}

EmbodiChain generates and scores all NMG-Bench requests independently of our training sampler (Table~\ref{tab:benchmark-population}).
Both suites evaluate a 7-DoF Franka FR3 with a Robotiq 2F-140 gripper and a 6-DoF PiPER V100 with its parallel gripper under fixed robot assets, joint orderings, base poses, and grasp TCP frames.
Free-space places both bases at the origin with zero yaw, whereas Atomic uses $180^{\circ}$ yaw, placing Franka at the origin with a $-0.01$\,m local-Z runtime-to-policy TCP offset and PiPER at $[-0.15,0,0.3]$\,m.
All methods receive identical starts, goal sequences, and masks; failed input preparation, missing backends, or runtime exceptions count as errors, and unsuccessful plans remain in the success denominator.

\begin{table*}[t]
  \centering
  \caption{Benchmark population per robot and method. Each Atomic batch contains eight reaching sequences; its five main tasks and two controls are reported separately.}
  \label{tab:benchmark-population}
  \small
  \begin{tabular*}{\textwidth}{@{\extracolsep{\fill}}lrrr@{}}
    \toprule
    Task group & Seeds & Batches & Sequences \\
    \midrule
    Free-space & 9 & 8,424 & 8,424 \\
    Atomic, five tasks & 16 & 240 & 1,920 \\
    Atomic, two controls & 16 & 96 & 768 \\
    \bottomrule
  \end{tabular*}
\end{table*}

\paragraph{Free-space suite.}
Across nine evaluation seeds (42001--42009) and lengths $K=1,\ldots,12$, each seed draws 12 combinations of four start conditions (nominal, random, near-limit, near-singular) and three target spacings (near, middle, far), giving 108 base geometries per $K$ (1,296 per robot).
Near, middle, and far spacings span $2.5\text{--}7.5\%$, $7.5\text{--}15\%$, and $15\text{--}25\%$ of arm reach in translation and $0.08\text{--}0.20$, $0.25\text{--}0.50$, and $0.60\text{--}1.00$\,rad in rotation, arranged along direct, L-turn, and S-curve layouts for $K\ge 3$ (constraining target poses only, not intermediate paths).
Near-limit starts place one joint within $1\text{--}4\%$ of a limit; near-singular starts pick the candidate among 32 perturbations with the smallest Jacobian singular-value ratio (scaling translation by $0.3$\,m).
A separate bounded \supplementterm{inverse kinematics}{IK} solver (100 damped least-squares iterations, eight restarts, $0.001$\,m and $0.01$\,rad tolerances) verifies that every FullPose target is reachable within joint limits; its joint solutions are withheld from Cartesian planners.
Each base geometry produces four homogeneous requests (Joint, Position, Orientation, FullPose) plus eligible mixed-type requests drawn from a 64-pattern pool of singletons, pairs, triples, and four-type permutations, yielding $5{,}400$ requests at $K=1\text{--}8$ and $3{,}024$ at $K=9\text{--}12$ per robot.

\paragraph{Atomic suite.}
Each Atomic skill supplies an ordered 3-to-6-stage sequence of TCP poses starting from a fixed arm configuration, including the pre-grasp, grasp, and lift prefix on Transport and Place (Table~\ref{tab:atomic-sequences}; Pour tilts $45^{\circ}$ about object-local X and returns upright, while AxisAlign aligns object-local $+Z$ with world $+Y$ as a full-pose target).
Sixteen evaluation seeds (43001--43016) generate eight sequences per seed in each of three perturbation domains: local translation ($\pm 0.04$\,m), planar pose ($\pm 0.08$\,m, $\pm 0.35$\,rad yaw), and workspace shell ($\pm 0.14$\,m, $\pm 0.7$\,rad yaw), totaling $384$ sequences per skill ($1{,}920$ main-task sequences plus $768$ MoveEndEffector/MoveJoints control sequences per robot).
Gripper commands, tracking controllers, and contact dynamics are not simulated, so Atomic rates measure multi-stage kinematic reaching rather than physical manipulation success.

\begin{table*}[t]
  \centering
  \caption{Complete target sequences for the five Atomic skills. Each stage specifies a TCP pose; the reported outcome is ordered reaching success.}
  \label{tab:atomic-sequences}
  \small
  \begin{tabular*}{\textwidth}{@{\extracolsep{\fill}}lrl@{}}
    \toprule
    Skill & $K$ & Ordered targets \\
    \midrule
    PickUp & 3 & Pre-grasp, grasp, lift \\
    Transport & 4 & Pre-grasp, grasp, lift, transport \\
    Place & 6 & Pre-grasp, grasp, lift, place approach, release pose, retract \\
    Pour & 5 & Pre-grasp, grasp, lift, tilt, return \\
    AxisAlign & 4 & Pre-grasp, grasp, lift, align \\
    \bottomrule
  \end{tabular*}
\end{table*}

\paragraph{Trajectory validation.}
Free-space validation retains native trajectory states and subdivides joint-space segments to at least 1,024 samples; Atomic validation takes the ordered union of native states and a distance-subdivided grid.
A trajectory achieves \emph{geometric success} if all states are finite, the initial state matches $q_0$ within $10^{-3}$\,rad, all joints stay within $[q^-,q^+]$ up to $10^{-5}$\,rad, and all $K$ goals are satisfied at strictly increasing sample indices within $0.01$\,m position, $0.1$\,rad geodesic rotation, and $0.01$\,rad max-joint error (FullPose requires both Cartesian bounds at the same sample).
\emph{Timed success} additionally requires a valid time parameterization with joint velocities within $\min(v_{\mathrm{asset}},2\,\mathrm{rad/s})$ and accelerations within $4\,\mathrm{rad/s}^2$ (retimed trajectories are re-validated after resampling).

\subsection{Offline Planner and Policy Baselines}
\label{app:planners}

\paragraph{cuRobo.}
cuRobo plans sequential trajectory segments on the GPU, starting each segment from the previous segment's terminal joint configuration (up to five attempts and $5$\,s of backend planning time per segment, interpolated at $0.01$\,s).
Joint goals use configuration-space planning, whereas Cartesian goals activate only the required terminal position and/or orientation costs ($0.01$\,m position tolerance and quaternion residual $2\sin(0.1/2)$ matching the $0.1$\,rad threshold).
Both suites use an empty obstacle world while retaining cuRobo's default URDF self-collision spheres ($0.01$\,m activation margin) and trajectory smoothness costs.

\paragraph{IK+TOPPRA.}
On FullPose and Atomic requests, IK+TOPPRA interpolates TCP position linearly and orientation via SLERP, solving IK at each sample before TOPPRA time parameterization (Franka uses EmbodiChain's analytical 7-DoF \texttt{FEPSolver} with redundancy search; PiPER uses 30-restart numerical DLS \texttt{PytorchSolver} on Free-space FullPose and analytical spherical-wrist \texttt{OPWSolver} on Atomic).
Because intermediate straight-line Cartesian poses must also admit IK solutions, this baseline imposes stricter path geometry on FullPose sequences than endpoint-only arrival.
On Position, Orientation, and Mixed requests, bounded damped least-squares IK (96 iterations, four restarts, damping $0.02$, tolerances $0.005$\,m and $0.05$\,rad) solves only the active Cartesian channels from the previous configuration, while Joint goals supply $q_i^\star$ directly.

\paragraph{NMG.}
Raw and retimed NMG share identical validation-selected policy weights, deterministic $u_t=\pi_\theta(o_t)$ execution, a $0.01$\,s control period, and a $30K$-step budget (up to 360 steps at $K=12$); retimed NMG applies TOPPRA to the resulting joint path.

\subsection{Closed-Loop Differential-IK Baselines}
\label{app:dls-baseline}
Unlike offline planners, \texttt{DLS} and \texttt{DLS-JL} step online inside NMG's exact feedback loop: identical starts, ordered masked goals with inactive target fields unread, per-step joint bounds $|\Delta q_{t,j}|\le b_j=0.2$\,rad, joint clipping to $[q^-,q^+]$, $30K$-step horizon, strict arrival advancement of at most one goal per step, and optional TOPPRA retiming preserving arrival indices.
On a Joint goal, both controllers command $\Delta\tilde{q}_t=k_q(q_{i_t}^\star-q_t)$.
On a Cartesian goal, let $\Delta p_t=p_{i_t}^\star-p(q_t)\in\mathbb{R}^3$ and $\Delta\omega_t=\log\bigl(R_{i_t}^\star R(q_t)^{\top}\bigr)^{\vee}\in\mathbb{R}^3$ denote the active position and $\mathrm{SO}(3)$ rotation errors, stacked according to $m_{i_t}$ into $\dot{x}_t=[\omega_p k_p\Delta p_t;\,k_R\Delta\omega_t]$, with $J_t$ the corresponding active rows of the manipulator Jacobian (translational rows weighted by $\omega_p$).
Standard damped least-squares (\texttt{DLS}) computes
\[
  \Delta\tilde{q}_t=J_t^{\top}\bigl(J_t J_t^{\top}+\lambda_{\mathrm{dls}}^2 I\bigr)^{-1}\dot{x}_t,
\]
scales $\Delta\tilde{q}_t$ uniformly whenever $\max_j|\Delta\tilde{q}_{t,j}|/b_j>1$ to preserve task-space direction, and clips $q_{t+1}=\operatorname{clip}(q_t+\Delta q_t,q^-,q^+)$.
The joint-limit-aware extension (\texttt{DLS-JL}) adds three classical mechanisms:
(1)~Chan--Dubey asymmetric joint-limit mobility weighting $W_t=\operatorname{diag}(w_{t,1},\ldots,w_{t,n})$ with gain $\gamma_{\mathrm{wl}}$ and $w_{t,j}\in[w_{\min},1]$ ($w_{\min}=0.02$), forming $J_{W,t}^{\sharp}=W_t J_t^{\top}(J_t W_t J_t^{\top}+\lambda_{\mathrm{dls}}^2 I)^{-1}$;
(2)~Li{\'e}geois null-space centering, $\Delta\tilde{q}_t=J_{W,t}^{\sharp}\dot{x}_t+(I-J_{W,t}^{\sharp}J_t)\,k_{\mathrm{null}}\bigl((q_{\mathrm{mid}}-q_t)/q_{\mathrm{span}}\bigr)$ with $q_{\mathrm{mid}}=(q^++q^-)/2$ and $q_{\mathrm{span}}=(q^+-q^-)/2$; and
(3)~single-pass redistribution of residual task motion across unsaturated joints ($n_{\mathrm{clamp}}\in\{0,1\}$) when an update hits a joint limit.
All gains and switches are tuned solely on each robot's 2,048-request validation set using NMG's validation ranking rule across 320 \texttt{DLS} and 128 \texttt{DLS-JL} grid candidates per robot (Table~\ref{tab:dls-hyperparams}), reaching $83.4\%$ and $88.4\%$ validation strict success on Franka (vs.\ $87.2\%$ for seed-2051 NMG) and $83.5\%$ and $86.4\%$ on PiPER (vs.\ $91.8\%$).

\begin{table*}[t]
  \centering
  \caption{Closed-loop differential-IK hyperparameters selected on each robot's 2,048-request $K=1\text{--}8$ validation set ($k_q=1.0$ and $w_{\min}=0.02$ for all rows). Validation grid search sets $k_{\mathrm{null}}=0$ on Franka \texttt{DLS-JL} and $n_{\mathrm{clamp}}=0$ on PiPER \texttt{DLS-JL}.}
  \label{tab:dls-hyperparams}
  \small
  \begin{tabular*}{\textwidth}{@{\extracolsep{\fill}}llrrrrrrr@{}}
    \toprule
    Robot & Variant & $k_p$ & $k_R$ & $\omega_p$ & $\lambda_{\mathrm{dls}}$ & $\gamma_{\mathrm{wl}}$ & $k_{\mathrm{null}}$ & $n_{\mathrm{clamp}}$ \\
    \midrule
    \multirow{2}{*}{Franka} & DLS & 0.80 & 1.50 & 1.0 & 0.20 & --- & --- & --- \\
     & DLS-JL & 1.00 & 1.25 & 2.0 & 0.20 & 0.75 & 0.00 & 1 \\
    \midrule
    \multirow{2}{*}{PiPER} & DLS & 1.00 & 1.50 & 5.0 & 0.20 & --- & --- & --- \\
     & DLS-JL & 0.80 & 1.00 & 5.0 & 0.20 & 0.05 & 0.08 & 0 \\
    \bottomrule
  \end{tabular*}
\end{table*}

\clearpage
\section{Extended Experimental Results}
\label{app:experiments}

\subsection{Learning from Scratch: APG versus PPO}

\begin{figure*}[t]
  \centering
  \includegraphics[width=\textwidth]{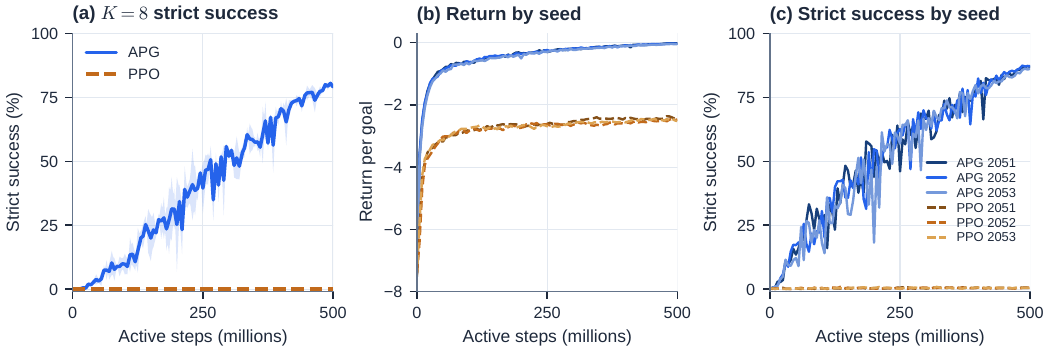}
  \caption{Supplementary Franka FR3 learning curves over 0--500M active steps (256 fixed cases per $K$). (a)~Eight-goal ($K=8$) strict success (3-seed mean $\pm 1$ s.d.). (b,c)~Per-seed validation return per goal and mean $K=1\text{--}8$ strict success.}
  \label{fig:learning-appendix}
\end{figure*}

\begin{figure*}[t]
  \centering
  \includegraphics[width=\textwidth]{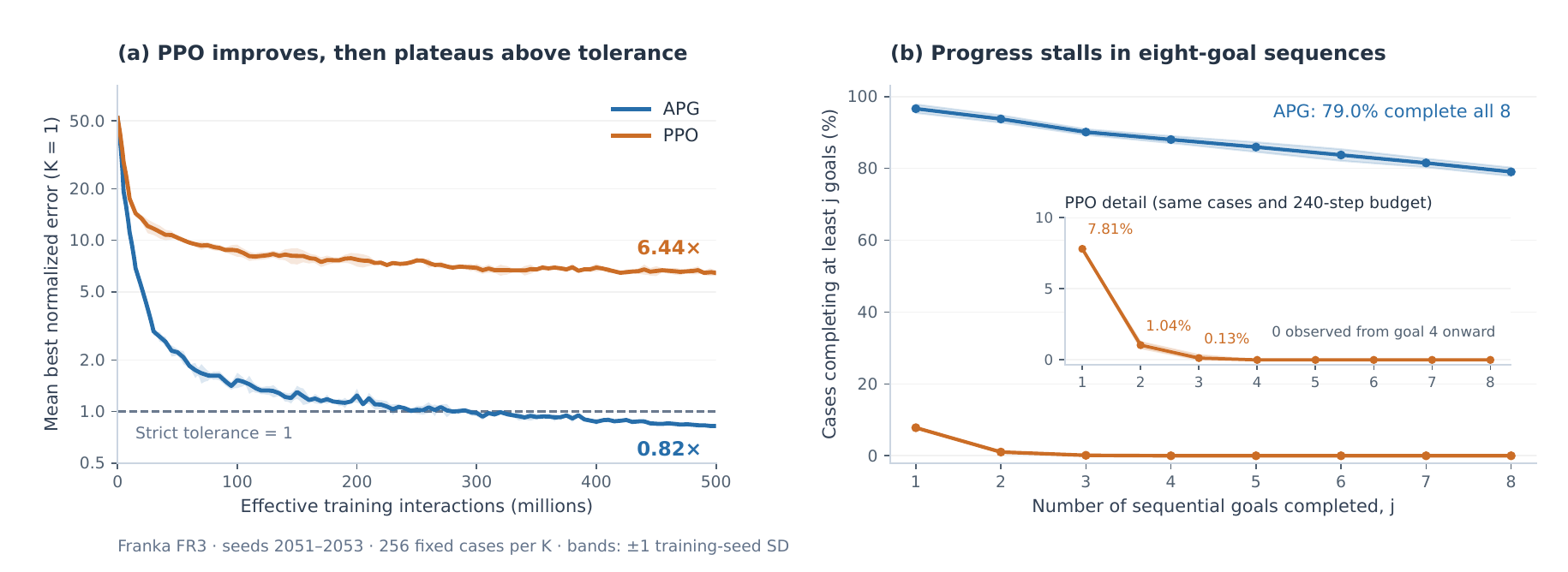}
  \caption{Precision and sequential-progress diagnostics (3-seed mean $\pm 1$ s.d.). (a)~Mean trajectory-minimum normalized error on $K=1$ validation cases (dashed line marks $1.0$). (b)~Fraction of $K=8$ validation cases completing at least $j$ sequential goals, with PPO enlarged in the inset.}
  \label{fig:ppo-bottleneck}
\end{figure*}

Table~\ref{tab:k1-min-errors} reports single-goal ($K=1$) mean trajectory-minimum errors on Franka FR3 at initialization and 500M steps, confirming that PPO learns coarse approach while stalling above strict tolerances.
Table~\ref{tab:learning-results} and Figure~\ref{fig:learning-appendix} add endpoint metrics, $K=8$ learning curves, and individual per-seed trajectories over 0--500M active steps (interpolated linearly to a 1M grid to compute 3-seed means, sample s.d., and normalized success AUC on the fixed 2,048-case validation set).
Figure~\ref{fig:ppo-bottleneck} pairs $K=1$ normalized minimum error against sequential goal progression on the 256 $K=8$ validation cases per seed: in PPO, only $(20,3,0)$, $(20,2,0)$, and $(20,3,1)$ cases reach at least one, two, and three goals across seeds 2051--2053, and none reach four or more.

\begin{table*}[t]
  \centering
  \caption{Single-goal ($K=1$) mean trajectory-minimum errors on Franka FR3 (3-seed mean $\pm$ s.d.\ at 0M initialization and 500M). Lower is better ($\downarrow$).}
  \label{tab:k1-min-errors}
  \small
  \begin{tabular}{@{}lrrr@{}}
    \toprule
    Metric & Init (0M) & PPO (500M) & APG (500M) \\
    \midrule
    Position, all (m) $\downarrow$ & $0.452\pm0.002$ & $0.062\pm0.002$ & $\mathbf{0.008\pm0.000}$ \\
    Position-only (m) $\downarrow$ & $0.351\pm0.001$ & $0.034\pm0.005$ & $\mathbf{0.008\pm0.000}$ \\
    Orientation (rad) $\downarrow$ & $1.366\pm0.006$ & $0.304\pm0.008$ & $\mathbf{0.077\pm0.002}$ \\
    Joint max error (rad) $\downarrow$ & $1.073\pm0.002$ & $0.096\pm0.008$ & $\mathbf{0.006\pm0.000}$ \\
    Normalized active error ($\times$ tol.) $\downarrow$ & $51.84\pm0.07$ & $6.44\pm0.25$ & $\mathbf{0.82\pm0.02}$ \\
    \bottomrule
  \end{tabular}
\end{table*}

\begin{table*}[t]
  \centering
  \caption{Franka FR3 (Robotiq 2F-140) at 500M active steps (3-seed mean $\pm$ sample s.d.\ on the 2,048-case validation set). Val.\ ret./goal is undiscounted validation return per goal; endpoint metrics interpolate observed evaluations at 500M; success AUC covers 0--500M; shared-host training time includes rollout overshoot and excludes validation.}
  \label{tab:learning-results}
  \small
  \begin{tabular}{@{}lrrrrr@{}}
    \toprule
    Method & Val.\ ret./goal & Success (\%) & $K=8$ (\%) & Success AUC & Time (h) \\
    \midrule
    APG & $-0.034 \pm 0.010$ & $86.73 \pm 0.50$ & $79.04 \pm 1.19$ & $0.526 \pm 0.009$ & $7.40 \pm 0.13$ \\
    PPO & $-2.488 \pm 0.027$ & $0.54 \pm 0.00$ & $0.00 \pm 0.00$ & $0.0038 \pm 0.0002$ & $8.41 \pm 0.80$ \\
    \bottomrule
  \end{tabular}
\end{table*}

\paragraph{Discounted PPO horizon-scaling study.}
To test whether standard discounting, tighter initial exploration, and shorter horizons resolve PPO's precision bottleneck, we trained eight additional 500M-step Franka runs with $\gamma=0.99$, GAE $\lambda=0.95$, linear-decay learning rate $10^{-4}$, zero entropy bonus, initial latent log s.d.\ $-1.5$, no value-loss clipping, and KL threshold $0.015$, sweeping training ceilings $K_{\max}\in\{1,2,3,4,5\}$ (seed 2051) and $K_{\max}=8$ (seeds 2051--2053).
Evaluated on the 2,048-case $K=1\text{--}8$ validation set (Table~\ref{tab:ppo-g99-horizon}), single-goal training ($K_{\max}=1$) reaches $59.0\%$ strict success on $K=1$, whereas raising $K_{\max}$ collapses even $K=1$ success to $36.7\%$ at $K_{\max}=2$, $8.2\%$ at $K_{\max}=3$, and $3.0\pm 1.0\%$ at $K_{\max}=8$ ($0.42\pm 0.17\%$ overall across $K=1\text{--}8$).

\begin{table*}[t]
  \centering
  \caption{Discounted PPO ($\gamma=0.99$, $\lambda=0.95$) horizon-scaling study on Franka FR3 at 500M active steps on the 2,048-case $K=1\text{--}8$ validation set ($K_{\max}=8$: mean $\pm 1$ s.d.\ over seeds 2051--2053; $K_{\max}\le 5$: seed 2051).}
  \label{tab:ppo-g99-horizon}
  \small
  \begin{tabular}{@{}lrrrrrr@{}}
    \toprule
    Training $K_{\max}$ & Seeds & Val.\ ret./goal & $K=1$ (\%) & $K=2$ (\%) & $K=8$ (\%) & Mean $K=1\text{--}8$ (\%) \\
    \midrule
    $1$ & 1 & $-4.18$ & $59.0$ & $45.7$ & $12.1$ & $28.1$ \\
    $2$ & 1 & $-5.12$ & $36.7$ & $21.9$ & $4.7$ & $14.1$ \\
    $3$ & 1 & $-5.61$ & $8.2$ & $2.0$ & $0.0$ & $1.5$ \\
    $4$ & 1 & $-5.42$ & $2.3$ & $0.4$ & $0.0$ & $0.3$ \\
    $5$ & 1 & $-5.38$ & $3.9$ & $0.4$ & $0.0$ & $0.5$ \\
    $8$ & 3 & $-5.65\pm 0.08$ & $3.0\pm 1.0$ & $0.4\pm 0.4$ & $0.0\pm 0.0$ & $0.42\pm 0.17$ \\
    \bottomrule
  \end{tabular}
\end{table*}

\clearpage
\subsection{NMG-Bench Breakdowns and Paired Comparisons}
\label{app:constraint-comparison}

\paragraph{Free-space family breakdown and confidence intervals.}
Table~\ref{tab:constraint-results} breaks down Free-space geometric success across the five sequence families, and Table~\ref{tab:free-space-intervals} reports 95\% percentile bootstrap intervals over 1,000 resamples of the nine evaluation-seed clusters (quantifying case-sampling uncertainty conditional on the fixed seed-2051 policies, rather than training-seed variation).
On Franka Free-space ($K=1\text{--}8$), paired evaluation-seed bootstrap differences (raw NMG minus closed-loop differential IK) are $+4.44$ percentage points ($95\%$ CI $[+3.74,+5.22]$) over \texttt{DLS} and $+3.74$ points ($[+3.15,+4.41]$) over \texttt{DLS-JL}.
Broken down by start condition, \texttt{DLS} and \texttt{DLS-JL} solve $99.4\text{--}100\%$ of nominal and random starts and $95.4\text{--}96.5\%$ of near-limit starts, but drop to $80.1\%$ and $81.2\%$ from near-singular starts (with zero joint-limit violations across all runs).

\begin{table*}[t]
  \centering
  \caption{Free-space benchmark geometric success (\%) by goal family and sequence-length range. Requests are weighted equally within each group. Mixed pools all eligible two-, three-, and four-type patterns. Each robot uses its validation-selected seed-2051 policy.}
  \label{tab:constraint-results}
  \small
  \begin{tabular*}{\textwidth}{@{\extracolsep{\fill}}clrrrrr@{}}
    \toprule
    $K$ & Method & Joint & Position & Orientation & FullPose & Mixed \\
    \midrule
    \multicolumn{7}{l}{\textit{Franka}} \\
    \multirow{4}{*}{1--8} & cuRobo & 96.9 & \textbf{100.0} & \textbf{100.0} & \textbf{100.0} & \textbf{98.4} \\
     & IK+TOPPRA & 87.3 & 66.9 & 67.6 & 86.0 & 82.3 \\
     & NMG raw & \textbf{100.0} & 99.5 & \textbf{100.0} & 94.1 & 97.8 \\
     & NMG retimed & \textbf{100.0} & 99.5 & \textbf{100.0} & 94.2 & 97.8 \\
    \midrule
    \multirow{4}{*}{9--12} & cuRobo & 95.6 & \textbf{100.0} & \textbf{100.0} & \textbf{100.0} & \textbf{98.2} \\
     & IK+TOPPRA & 78.0 & 61.8 & 62.0 & 83.6 & 79.9 \\
     & NMG raw & \textbf{96.3} & 97.2 & \textbf{100.0} & 90.3 & 93.6 \\
     & NMG retimed & 96.1 & 97.2 & \textbf{100.0} & 90.3 & 93.8 \\
    \midrule
    \multicolumn{7}{l}{\textit{PiPER}} \\
    \multirow{4}{*}{1--8} & cuRobo & 99.2 & \textbf{100.0} & \textbf{100.0} & \textbf{100.0} & \textbf{99.6} \\
     & IK+TOPPRA & 90.6 & 67.1 & 66.0 & 75.8 & 86.1 \\
     & NMG raw & \textbf{100.0} & \textbf{100.0} & \textbf{100.0} & 92.0 & 98.3 \\
     & NMG retimed & \textbf{100.0} & \textbf{100.0} & \textbf{100.0} & 92.1 & 98.3 \\
    \midrule
    \multirow{4}{*}{9--12} & cuRobo & 98.8 & \textbf{100.0} & \textbf{100.0} & \textbf{100.0} & \textbf{99.6} \\
     & IK+TOPPRA & 82.6 & 62.0 & 60.9 & 76.2 & 85.1 \\
     & NMG raw & \textbf{99.5} & 99.3 & \textbf{100.0} & 89.1 & 97.7 \\
     & NMG retimed & \textbf{99.5} & 99.5 & \textbf{100.0} & 89.1 & 97.7 \\
    \bottomrule
  \end{tabular*}
\end{table*}
\begin{table*}[t]
  \centering
  \caption{Free-space benchmark success (\%) with 95\% evaluation-seed bootstrap intervals. Each robot and method covers 5,400 requests at $K=1$--$8$ and 3,024 at $K=9$--$12$. Intervals use 1,000 resamples of nine seed clusters, are conditional on the selected policy, and do not measure training-seed variation.}
  \label{tab:free-space-intervals}
  \small
  \begin{tabular}{@{}llcc@{}}
    \toprule
    $K$ & Method & Geometry & Timed \\
    \midrule
    \multicolumn{4}{l}{\textit{Franka}} \\
    \multirow{4}{*}{1--8} & cuRobo & 98.9 [98.1, 99.5] & 98.9 [98.1, 99.5] \\
     & IK+TOPPRA & 78.9 [77.3, 80.6] & 78.9 [77.3, 80.6] \\
     & NMG raw & 98.2 [97.4, 98.8] & N/A \\
     & NMG retimed & 98.2 [97.4, 98.8] & 98.2 [97.4, 98.8] \\
    \midrule
    \multirow{4}{*}{9--12} & cuRobo & 98.6 [97.5, 99.4] & 98.6 [97.5, 99.4] \\
     & IK+TOPPRA & 75.0 [72.5, 77.6] & 75.0 [72.5, 77.6] \\
     & NMG raw & 94.9 [93.4, 96.4] & N/A \\
     & NMG retimed & 95.0 [93.3, 96.4] & 95.0 [93.3, 96.4] \\
    \midrule
    \multicolumn{4}{l}{\textit{PiPER}} \\
    \multirow{4}{*}{1--8} & cuRobo & 99.7 [99.5, 99.9] & 99.7 [99.5, 99.9] \\
     & IK+TOPPRA & 78.9 [76.9, 80.9] & 78.9 [76.9, 80.9] \\
     & NMG raw & 98.1 [97.6, 98.5] & N/A \\
     & NMG retimed & 98.1 [97.6, 98.6] & 98.1 [97.6, 98.6] \\
    \midrule
    \multirow{4}{*}{9--12} & cuRobo & 99.7 [99.3, 99.9] & 99.7 [99.3, 99.9] \\
     & IK+TOPPRA & 76.7 [73.9, 79.7] & 76.7 [73.9, 79.7] \\
     & NMG raw & 97.3 [96.7, 97.9] & N/A \\
     & NMG retimed & 97.3 [96.7, 97.9] & 97.3 [96.7, 97.9] \\
    \bottomrule
  \end{tabular}
\end{table*}

\paragraph{Atomic controls, perturbation domains, and confidence intervals.}
Tables~\ref{tab:atomic-control-results} and~\ref{tab:atomic-domain-results} report the two Atomic control tasks (MoveEndEffector and MoveJoints) and the three object-perturbation domains, and Table~\ref{tab:atomic-intervals} gives 95\% paired bootstrap intervals from 10,000 resamples of the 16 evaluation seeds (raw NMG minus cuRobo: $-11.46$ points on Franka, CI $[-12.34,-10.52]$; $+4.38$ points on PiPER, CI $[+2.92,+5.94]$).
On PiPER Atomic ($1{,}920$ main sequences), \texttt{DLS-JL} solves $1{,}727/1{,}920$ ($89.9\%$), whereas raw NMG solves $1{,}744/1{,}920$ ($90.8\%$; $+16.51$ points, CI $[+15.47,+17.66]$ over \texttt{DLS} and $+0.89$ points, CI $[+0.26,+1.56]$ over \texttt{DLS-JL}) and retimed NMG solves $1{,}745/1{,}920$ ($90.9\%$).
TOPPRA retiming likewise raises PiPER \texttt{DLS} from $74.32\%$ to $74.79\%$, with zero aggregate regressions across all \texttt{DLS} and \texttt{DLS-JL} suites.

\begin{table*}[t]
  \centering
  \caption{Atomic control reaching success (\%). Each entry includes 384 outcomes: three domains, sixteen evaluation seeds and eight rows per request. $K$ counts ordered targets. These controls are excluded from the main-task aggregate.}
  \label{tab:atomic-control-results}
  \small
  \begin{tabular*}{\textwidth}{@{\extracolsep{\fill}}llcrrrr@{}}
    \toprule
    Robot & Control & $K$ & cuRobo & IK+TOPPRA$^{\dagger}$ & NMG raw & NMG retimed \\
    \midrule
    \multirow{2}{*}{Franka} & MoveEndEffector & 2 & \textbf{100.0} & 98.7 & \textbf{100.0} & \textbf{100.0} \\
     & MoveJoints & 1 & \textbf{100.0} & \textbf{100.0} & \textbf{100.0} & \textbf{100.0} \\
    \midrule
    \multirow{2}{*}{PiPER} & MoveEndEffector & 2 & 87.0 & 75.0 & \textbf{95.3} & \textbf{95.3} \\
     & MoveJoints & 1 & \textbf{100.0} & \textbf{100.0} & \textbf{100.0} & \textbf{100.0} \\
    \bottomrule
  \end{tabular*}
  \par\smallskip
  \begin{minipage}{\textwidth}\footnotesize
    $^{\dagger}$IK+TOPPRA adds Cartesian-line intermediate IK requirements to FullPose requests and is a restricted diagnostic baseline.
  \end{minipage}
\end{table*}
\begin{table*}[t]
  \centering
  \caption{Atomic reaching success (\%) by perturbation domain, pooling the five main tasks. Each entry contains 640 outcomes; controls are excluded.}
  \label{tab:atomic-domain-results}
  \small
  \begin{tabular*}{\textwidth}{@{\extracolsep{\fill}}llrrrr@{}}
    \toprule
    Robot & Domain & cuRobo & IK+TOPPRA$^{\dagger}$ & NMG raw & NMG retimed \\
    \midrule
    \multirow{3}{*}{Franka} & Local translation & \textbf{100.0} & 98.4 & 78.4 & 78.4 \\
     & Planar pose & \textbf{99.7} & 97.8 & 92.2 & 92.2 \\
     & Workspace shell & \textbf{99.7} & 96.2 & 94.4 & 94.4 \\
    \midrule
    \multirow{3}{*}{PiPER} & Local translation & 87.2 & 54.2 & 96.7 & \textbf{96.9} \\
     & Planar pose & 87.2 & 47.5 & \textbf{91.2} & \textbf{91.2} \\
     & Workspace shell & \textbf{85.0} & 45.6 & 84.5 & 84.5 \\
    \bottomrule
  \end{tabular*}
  \par\smallskip
  \begin{minipage}{\textwidth}\footnotesize
    $^{\dagger}$IK+TOPPRA adds Cartesian-line intermediate IK requirements to FullPose requests and is a restricted diagnostic baseline.
  \end{minipage}
\end{table*}
\begin{table*}[t]
  \centering
  \caption{Atomic main-task reaching success and 95\% evaluation-seed intervals. Differences are paired NMG minus cuRobo, in percentage points. All intervals use 10,000 resamples of sixteen seed clusters, retain the task/domain/row pairing, and are conditional on the selected policy rather than training-seed variation.}
  \label{tab:atomic-intervals}
  \small
  \begin{tabular*}{\textwidth}{@{\extracolsep{\fill}}llcc@{}}
    \toprule
    Robot & Method & Success (\%) & Difference (pp) \\
    \midrule
    \multirow{4}{*}{Franka} & cuRobo & 99.8 [99.6, 99.9] & --- \\
     & IK+TOPPRA$^{\dagger}$ & 97.5 [96.9, 98.1] & --- \\
     & NMG raw & 88.3 [87.5, 89.2] & -11.5 [-12.3, -10.5] \\
     & NMG retimed & 88.3 [87.5, 89.2] & -11.5 [-12.3, -10.5] \\
    \midrule
    \multirow{4}{*}{PiPER} & cuRobo & 86.5 [85.0, 87.6] & --- \\
     & IK+TOPPRA$^{\dagger}$ & 49.1 [47.5, 50.8] & --- \\
     & NMG raw & 90.8 [90.0, 91.7] & +4.4 [+2.9, +5.9] \\
     & NMG retimed & 90.9 [90.0, 91.8] & +4.4 [+3.1, +5.9] \\
    \bottomrule
  \end{tabular*}
  \par\smallskip
  \begin{minipage}{\textwidth}\footnotesize
    $^{\dagger}$IK+TOPPRA adds Cartesian-line intermediate IK requirements to FullPose requests and is a restricted diagnostic baseline.
  \end{minipage}
\end{table*}

\begin{figure*}[t]
  \centering
  \includegraphics[width=\textwidth]{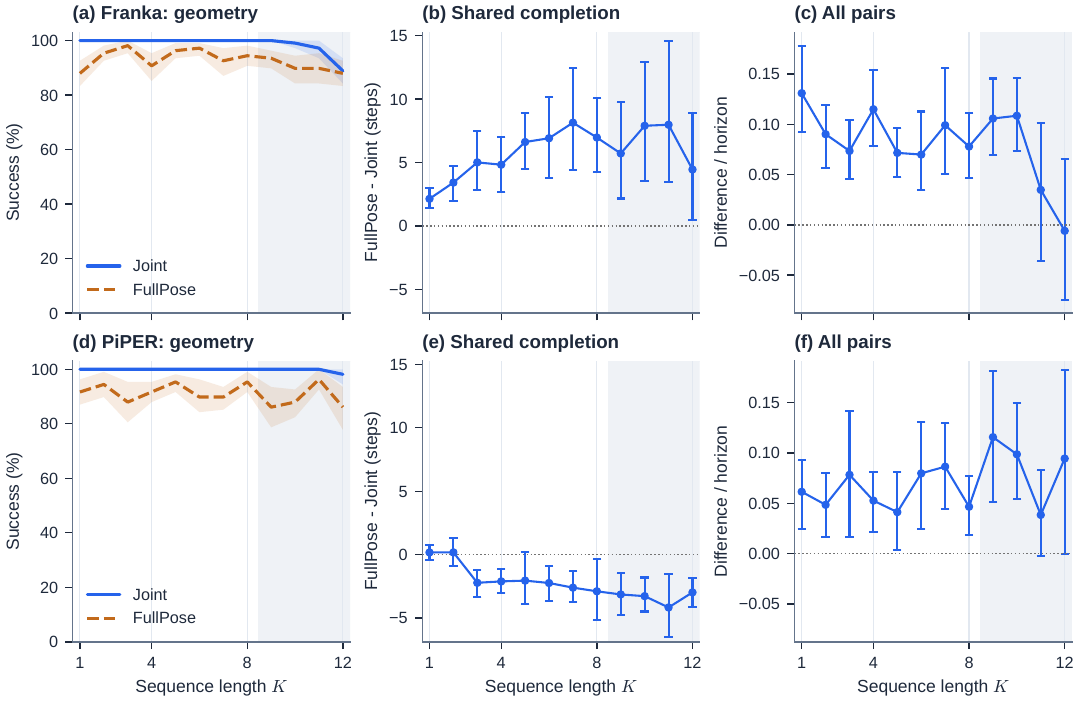}
  \caption{NMG raw on paired Free-space Joint and FullPose requests for Franka (top) and PiPER (bottom), with 108 pairs per $K$ and 95\% evaluation-seed bootstrap bands (gray shading marks unseen lengths $K=9\text{--}12$). Left: geometric success. Middle: $T_{\mathrm{FullPose}}-T_{\mathrm{Joint}}$ on pairs completed under both specifications. Right: all-case difference normalized by $30K$.}
  \label{fig:paired-constraints}
\end{figure*}

\paragraph{Paired Joint versus FullPose comparison.}
To isolate goal-space difficulty from target geometry, we compare Joint and FullPose specifications on all 1,296 shared Free-space geometries per robot (108 pairs per $K$, sharing identical $q_0$ and target poses, with the generator's IK solutions supplying the Joint targets and withheld from FullPose).
Table~\ref{tab:paired-constraint-results} reports paired geometric-success differences, and Table~\ref{tab:paired-completion} alongside Figure~\ref{fig:paired-constraints} compares native policy completion steps $T$ (both on shared completions $T_{\mathrm{FullPose}}-T_{\mathrm{Joint}}$ and over all pairs by assigning non-completions $30K$ and normalizing by $30K$).
Across both robots and length ranges, FullPose lowers NMG success by $6\text{--}10$ points and increases all-case normalized completion steps relative to Joint targets.

\begin{table*}[t]
  \centering
  \caption{FullPose minus Joint geometry success (percentage points), with 95\% paired evaluation-seed intervals. Each robot and method has 864 pairs at $K=1$--$8$ and 432 at $K=9$--$12$. Positive differences favor FullPose.}
  \label{tab:paired-constraint-results}
  \small
  \begin{tabular}{@{}llcc@{}}
    \toprule
    Robot & Method & $K=1$--$8$ & $K=9$--$12$ \\
    \midrule
    Franka & cuRobo & $+3.1$ [$+1.6$, $+5.0$] & $+4.4$ [$+2.1$, $+7.2$] \\
     & IK+TOPPRA & $-1.3$ [$-4.7$, $+2.0$] & $+5.6$ [$+0.2$, $+10.9$] \\
     & NMG raw & $-5.9$ [$-8.3$, $-3.8$] & $-6.0$ [$-9.7$, $-2.3$] \\
     & NMG retimed & $-5.8$ [$-8.2$, $-3.7$] & $-5.8$ [$-9.5$, $-2.1$] \\
    \midrule
    PiPER & cuRobo & $+0.8$ [$+0.3$, $+1.4$] & $+1.2$ [$+0.2$, $+2.1$] \\
     & IK+TOPPRA & $-14.8$ [$-18.6$, $-11.9$] & $-6.5$ [$-9.5$, $-3.7$] \\
     & NMG raw & $-8.0$ [$-10.2$, $-5.9$] & $-10.4$ [$-13.9$, $-6.9$] \\
     & NMG retimed & $-7.9$ [$-10.1$, $-5.7$] & $-10.4$ [$-13.9$, $-6.9$] \\
    \bottomrule
  \end{tabular}
\end{table*}
\begin{table*}[t]
  \centering
  \caption{NMG raw completion-step differences (FullPose minus Joint), with 95\% paired evaluation-seed intervals. Shared steps use only pairs completed on both native trajectories. The all-pair measure assigns incomplete requests their $30K$ horizon and divides each pair's step difference by that horizon; positive values favor Joint.}
  \label{tab:paired-completion}
  \small
  \begin{tabular}{@{}lcrcc@{}}
    \toprule
    Robot & $K$ & Shared pairs & Shared steps & All-pair normalized difference \\
    \midrule
    Franka & 1--8 & 811 & $+5.53$ [$+4.05$, $+7.10$] & $+0.091$ [$+0.064$, $+0.120$] \\
     & 9--12 & 362 & $+6.58$ [$+3.45$, $+10.42$] & $+0.061$ [$+0.021$, $+0.103$] \\
    \midrule
    PiPER & 1--8 & 790 & $-1.71$ [$-2.61$, $-0.78$] & $+0.062$ [$+0.043$, $+0.079$] \\
     & 9--12 & 380 & $-3.41$ [$-4.66$, $-2.15$] & $+0.087$ [$+0.054$, $+0.120$] \\
    \bottomrule
  \end{tabular}
\end{table*}

\clearpage
\subsection{Closed-Loop Reactivity and Runtime Details}
\label{app:behavior}

\paragraph{Target holding, infeasibility, and disturbance-recovery diagnostics.}
We evaluate the validation-selected Franka and PiPER policies on 660 diagnostic sequences per robot over four seeds and $K\in\{1,2,8,12\}$ (Table~\ref{tab:behavior-diagnostics}), separating witness-certified reachable sequences (480 cases: 224 motion and 256 holding), geometrically infeasible targets (108 cases), two-step insufficient-budget probes (36 cases), and uncertified orientation probes (36 cases, solved in 35/36 Franka and 36/36 PiPER trials).
Both robots reach $480/480$ reachable sequences and $0/144$ infeasible or insufficient-budget sequences (failing by timeout rather than false completion).
During 100 post-arrival holding steps without disturbance, Franka and PiPER stay continuously inside strict tolerances in $184/192$ and $192/192$ trials, respectively.

To test recovery across disturbance scales, we inject per-joint displacements within joint limits of $\|\Delta q\|_\infty\in\{0.03,0.10,0.20,0.50,1.00\}$\,rad ($0.15b$ to $5b$) after arrival across 64 holding cases per robot alongside \texttt{DLS} and \texttt{DLS-JL} (Table~\ref{tab:perturbation-sweep}).
Franka NMG re-settles and holds for the final 20 steps in $63/64$ ($98.4\%$) trials at every magnitude up to $1.00$\,rad ($93.9\times$ median spike error), while PiPER NMG settles in $64/64$ ($100.0\%$) up to $0.50$\,rad and $60/64$ ($93.8\%$) at $1.00$\,rad, outperforming \texttt{DLS} and \texttt{DLS-JL} ($56/64$, $87.5\%$).
Under isotropic $\|\Delta q\|_2=1.00$\,rad perturbations, PiPER NMG recovers in $64/64$ trials in a median of $3$ steps.
On 64 mid-flight target-switch trials per robot, NMG, \texttt{DLS}, and \texttt{DLS-JL} each reach the updated goal in $64/64$ ($100.0\%$) trials (median $6.0\text{--}7.5$ post-switch steps for NMG).

\begin{table*}[t]
  \centering
  \small
  \caption{Checkpoint behavior outcomes, shown as successful/requested episodes. The first row and final four rows count ordered arrivals; the holding rows use the stated hold or recovery criterion. $K=1,2,8$ are pooled, with $K=12$ reported separately. All 256 holding episodes per robot reached their goals, so conditional-on-arrival and unconditional holding denominators coincide here. Strict holding includes the arrival state and all 100 subsequent states, including the injected displacement in perturbed trials; recovery requires a final 20-step satisfied interval.}
  \label{tab:behavior-diagnostics}
  \begin{tabular}{@{}lrrrr@{}}
    \toprule
    & \multicolumn{2}{c}{Franka} & \multicolumn{2}{c}{PiPER} \\
    \cmidrule(lr){2-3}\cmidrule(l){4-5}
    Diagnostic & $K=1,2,8$ & $K=12$ & $K=1,2,8$ & $K=12$ \\
    \midrule
    Witnessed reachable motion & 168/168 & 56/56 & 168/168 & 56/56 \\
    \midrule
    Strict hold: initial target & 48/48 & 15/16 & 48/48 & 16/16 \\
    Strict hold: after motion & 44/48 & 15/16 & 48/48 & 16/16 \\
    Strict hold: repeated targets & 47/48 & 15/16 & 48/48 & 16/16 \\
    Strict hold: after perturbation & 7/48 & 2/16 & 4/48 & 1/16 \\
    Recovery after perturbation & 48/48 & 15/16 & 48/48 & 16/16 \\
    \midrule
    Joint-limit violation & 0/24 & 0/12 & 0/24 & 0/12 \\
    Outside workspace & 0/48 & 0/24 & 0/48 & 0/24 \\
    Insufficient control budget & 0/24 & 0/12 & 0/24 & 0/12 \\
    Unknown orientation reachability & 23/24 & 12/12 & 24/24 & 12/12 \\
    \bottomrule
  \end{tabular}
\end{table*}
\begin{table*}[t]
  \centering
  \caption{Closed-loop perturbation-recovery sweep across joint-disturbance magnitudes $\|\Delta q\|_\infty \in \{0.03, 0.10, 0.20, 0.50, 1.00\}$\,rad ($0.15\times$ to $5\times$ the $0.20$\,rad per-step displacement bound $b$; 64 trials per cell spanning all four goal types and $K\in\{1,2,8,12\}$). Spike reports median normalized active-goal error immediately after the joint perturbation; Settled (\%) requires recovering and maintaining strict arrival tolerances across the final 20 post-perturbation steps; Steps report median / 90th-percentile recovery steps among settled trials.}
  \label{tab:perturbation-sweep}
  \small
  \setlength{\tabcolsep}{3pt}
  \begin{tabular*}{\textwidth}{@{\extracolsep{\fill}}llrrrrrrr@{}}
    \toprule
     &  &  & \multicolumn{2}{c}{NMG} & \multicolumn{2}{c}{DLS} & \multicolumn{2}{c}{DLS-JL} \\
    \cmidrule(lr){4-5}\cmidrule(lr){6-7}\cmidrule(lr){8-9}
    Robot & $\|\Delta q\|_\infty$ (rad) & \shortstack{Spike\\($\times$ tol.)} & \shortstack{Settled\\(\%)} & \shortstack{Steps\\(med / p90)} & \shortstack{Settled\\(\%)} & \shortstack{Steps\\(med / p90)} & \shortstack{Settled\\(\%)} & \shortstack{Steps\\(med / p90)} \\
    \midrule
    \multirow{5}{*}{Franka} & $0.03$ ($0.15b$) & $3.2\times$ & 98.4 & 1.0 / 2.0 & \textbf{100.0} & 1.0 / 2.0 & \textbf{100.0} & 1.0 / 1.0 \\
     & $0.10$ ($0.5b$) & $10.2\times$ & 98.4 & 2.0 / 5.0 & \textbf{100.0} & 2.0 / 3.0 & \textbf{100.0} & 1.0 / 2.0 \\
     & $0.20$ ($1.0b$) & $20.2\times$ & 98.4 & 3.0 / 4.0 & \textbf{100.0} & 2.0 / 5.0 & \textbf{100.0} & 1.5 / 3.0 \\
     & $0.50$ ($2.5b$) & $50.2\times$ & 98.4 & 4.0 / 7.0 & \textbf{100.0} & 3.5 / 10.0 & \textbf{100.0} & 3.0 / 6.0 \\
     & $1.00$ ($5.0b$) & $93.9\times$ & 98.4 & 7.0 / 11.0 & \textbf{100.0} & 6.5 / 21.0 & \textbf{100.0} & 6.5 / 14.0 \\
    \midrule
    \multirow{5}{*}{PiPER} & $0.03$ ($0.15b$) & $2.4\times$ & \textbf{100.0} & 1.0 / 1.0 & \textbf{100.0} & 1.0 / 1.0 & \textbf{100.0} & 1.0 / 1.0 \\
     & $0.10$ ($0.5b$) & $8.0\times$ & \textbf{100.0} & 1.0 / 2.0 & \textbf{100.0} & 1.0 / 2.0 & \textbf{100.0} & 1.0 / 2.0 \\
     & $0.20$ ($1.0b$) & $16.0\times$ & \textbf{100.0} & 2.0 / 2.0 & \textbf{100.0} & 2.0 / 3.0 & \textbf{100.0} & 2.0 / 3.0 \\
     & $0.50$ ($2.5b$) & $39.0\times$ & \textbf{100.0} & 4.0 / 5.0 & \textbf{100.0} & 4.0 / 7.0 & \textbf{100.0} & 4.0 / 7.0 \\
     & $1.00$ ($5.0b$) & $70.7\times$ & \textbf{93.8} & 6.0 / 8.1 & 87.5 & 6.5 / 16.0 & 87.5 & 7.0 / 17.0 \\
    \bottomrule
  \end{tabular*}
\end{table*}

\paragraph{Serial runtime protocol and full workload tables.}
Runtime benchmarks run Franka with its seed-2051 policy on a single NVIDIA RTX PRO 5000 (72\,GB) GPU (PyTorch 2.11, CUDA 12.8, cuRobo 0.9, TF32 disabled), using 32 frozen requests per homogeneous family at $K\in\{1,8,12\}$ and batch sizes $B\in\{1,8,32\}$ plus 32 Mixed sequences at $K\in\{8,12\}$ and $B=1$.
Each configuration runs one warm-up followed by three CUDA-synchronized serial calls per batch, timing host--device transfers, FK, and TOPPRA retiming while excluding setup and post-hoc validation.
NMG compiles observation construction, the Transformer actor, action clipping, fused FK, and arrival checks into one \texttt{torch.compile} (\texttt{reduce-overhead}, \texttt{fullgraph=True}) CUDA Graph per batch size, matching eager and ONNX Runtime geometry validity across all 38 workloads.
On FullPose $K=8$ at $B=1$, two of 32 requests exhaust the 240-step budget, raising NMG raw's max call time to $69.05$\,ms versus $12.31$\,ms median.
Table~\ref{tab:performance-singlestep} breaks down single-step closed-loop latency across batch sizes ($0.145$\,ms compiled policy forward pass and $0.304$\,ms full closed-loop step at $B=1$), and Tables~\ref{tab:performance-b1}--\ref{tab:performance-b32} report all $B=1,8,32$ workloads, followed by native $B=32,64$ throughput scaling.

\begin{table*}[t]
  \centering
  \caption{Single-step closed-loop computation latency and step rate on Franka (TF32 disabled, 500 CUDA-event-timed iterations after 60 warm-up steps). Compiled NMG policy, full NMG closed-loop step (observation construction, Transformer actor, action clipping, fused forward kinematics, and arrival check), and analytical closed-loop differential-IK steps (DLS and DLS-JL) each execute inside one \texttt{torch.compile} CUDA Graph; ONNX Runtime GPU I/O binding inserts six internal host--device \texttt{Memcpy} nodes that disable CUDA Graphs.}
  \label{tab:performance-singlestep}
  \small
  \setlength{\tabcolsep}{3.5pt}
  \begin{tabular*}{\textwidth}{@{\extracolsep{\fill}}rrrrrrrrr@{}}
    \toprule
     & \multicolumn{2}{c}{NMG Uncompiled} & \multicolumn{2}{c}{NMG Policy} & \multicolumn{2}{c}{NMG Full Step} & DLS Step & DLS-JL Step \\
    \cmidrule(lr){2-3}\cmidrule(lr){4-5}\cmidrule(lr){6-7}
    $B$ & Eager (ms) & ORT (ms) & ms $\downarrow$ & steps/s $\uparrow$ & ms $\downarrow$ & steps/s $\uparrow$ & ms $\downarrow$ & ms $\downarrow$ \\
    \midrule
    1 & 1.066 & 0.910 & 0.145 & 6,886 & 0.304 & 3,288 & 0.235 & 0.293 \\
    8 & 1.229 & 0.940 & 0.193 & 5,173 & 0.354 & 2,827 & 0.230 & 0.276 \\
    32 & 1.365 & 0.906 & 0.229 & 4,367 & 0.387 & 2,583 & 0.232 & 0.279 \\
    64 & 1.164 & 0.913 & 0.241 & 4,148 & 0.397 & 2,520 & 0.237 & 0.279 \\
    \bottomrule
  \end{tabular*}
\end{table*}

\begin{table*}[t]
  \centering
  \caption{Serial Free-space performance at $B=1$. Each method reports median complete-call latency (ms) and returned-request throughput (req/s). Every workload uses 32 distinct source requests with one warm-up and three measured repetitions per packed request. Unsuccessful plans remain in all timing statistics.}
  \label{tab:performance-b1}
  \scriptsize
  \setlength{\tabcolsep}{3pt}
  \begin{tabular*}{\textwidth}{@{\extracolsep{\fill}}lcrrrrrrrr@{}}
    \toprule
     &  & \multicolumn{2}{c}{cuRobo} & \multicolumn{2}{c}{IK+TOPPRA} & \multicolumn{2}{c}{NMG raw} & \multicolumn{2}{c}{NMG retimed} \\
    Family & $K$ & ms $\downarrow$ & req/s $\uparrow$ & ms $\downarrow$ & req/s $\uparrow$ & ms $\downarrow$ & req/s $\uparrow$ & ms $\downarrow$ & req/s $\uparrow$ \\
    \midrule
    \multicolumn{10}{l}{\textit{Franka}} \\
    Joint & 1 & 14.25 & 65.74 & \textbf{3.17} & \textbf{306.62} & 8.39 & 109.49 & 15.48 & 42.64 \\
    Joint & 8 & 89.46 & 10.01 & \textbf{3.64} & \textbf{273.54} & 11.32 & 73.91 & 17.99 & 50.47 \\
    Joint & 12 & 132.64 & 7.24 & \textbf{3.73} & \textbf{263.22} & 9.55 & 37.94 & 19.14 & 25.18 \\
    Position & 1 & 16.01 & 62.28 & 15.08 & 91.19 & \textbf{6.52} & \textbf{145.93} & 11.91 & 81.29 \\
    Position & 8 & 103.34 & 9.68 & 96.05 & 14.31 & \textbf{13.27} & \textbf{50.80} & 20.01 & 40.27 \\
    Position & 12 & 153.93 & 6.30 & 71.93 & 12.40 & \textbf{13.72} & \textbf{69.61} & 23.21 & 41.45 \\
    Orientation & 1 & 16.52 & 60.68 & 15.31 & 84.42 & \textbf{6.51} & \textbf{153.86} & 11.68 & 84.91 \\
    Orientation & 8 & 104.39 & 9.52 & 39.70 & 19.58 & \textbf{10.08} & \textbf{96.67} & 18.48 & 53.75 \\
    Orientation & 12 & 156.89 & 6.22 & 49.42 & 15.66 & \textbf{12.45} & \textbf{79.67} & 23.01 & 38.29 \\
    FullPose & 1 & 16.43 & 60.58 & 17.13 & 46.74 & \textbf{6.93} & \textbf{131.82} & 11.67 & 79.26 \\
    FullPose & 8 & 103.84 & 9.24 & 19.51 & 37.68 & \textbf{12.31} & \textbf{57.00} & 21.39 & 36.50 \\
    FullPose & 12 & 151.41 & 6.61 & 27.77 & \textbf{33.59} & \textbf{14.99} & 33.38 & 24.09 & 24.18 \\
    Mixed & 8 & 139.60 & 7.22 & 56.12 & 17.36 & \textbf{11.79} & \textbf{73.07} & 20.23 & 45.79 \\
    Mixed & 12 & 206.14 & 4.88 & 78.93 & 12.23 & \textbf{14.31} & \textbf{45.51} & 24.12 & 31.13 \\
    \bottomrule
  \end{tabular*}
\end{table*}
\begin{table*}[t]
  \centering
  \caption{Serial Free-space performance at $B=8$. Each method reports median complete-call latency (ms) and returned-request throughput (req/s). Every workload uses 32 distinct source requests with one warm-up and three measured repetitions per packed request. Unsuccessful plans remain in all timing statistics.}
  \label{tab:performance-b8}
  \scriptsize
  \setlength{\tabcolsep}{3pt}
  \begin{tabular*}{\textwidth}{@{\extracolsep{\fill}}lcrrrrrrrr@{}}
    \toprule
     &  & \multicolumn{2}{c}{cuRobo} & \multicolumn{2}{c}{IK+TOPPRA} & \multicolumn{2}{c}{NMG raw} & \multicolumn{2}{c}{NMG retimed} \\
    Family & $K$ & ms $\downarrow$ & req/s $\uparrow$ & ms $\downarrow$ & req/s $\uparrow$ & ms $\downarrow$ & req/s $\uparrow$ & ms $\downarrow$ & req/s $\uparrow$ \\
    \midrule
    \multicolumn{10}{l}{\textit{Franka}} \\
    Joint & 1 & 16.52 & 476.76 & \textbf{3.53} & \textbf{2201.04} & 10.10 & 733.71 & 15.11 & 477.40 \\
    Joint & 8 & 109.84 & 44.01 & \textbf{4.44} & \textbf{1779.03} & 17.99 & 421.54 & 27.48 & 281.44 \\
    Joint & 12 & 156.24 & 41.38 & \textbf{4.58} & \textbf{1684.13} & 111.65 & 71.62 & 142.55 & 54.54 \\
    Position & 1 & 18.59 & 430.26 & 16.80 & 473.52 & \textbf{9.03} & \textbf{786.89} & 13.65 & 516.65 \\
    Position & 8 & 123.55 & 64.28 & 106.61 & 73.25 & \textbf{20.84} & \textbf{165.64} & 30.25 & 125.75 \\
    Position & 12 & 183.44 & 42.70 & 153.72 & 53.02 & \textbf{20.78} & \textbf{381.10} & 31.57 & 247.94 \\
    Orientation & 1 & 21.19 & 361.15 & 15.56 & 505.64 & \textbf{6.74} & \textbf{1182.73} & 12.62 & 626.33 \\
    Orientation & 8 & 147.45 & 54.81 & 96.05 & 83.52 & \textbf{11.90} & \textbf{673.01} & 20.66 & 382.58 \\
    Orientation & 12 & 185.51 & 43.30 & 142.08 & 56.14 & \textbf{14.54} & \textbf{537.65} & 24.65 & 312.35 \\
    FullPose & 1 & 18.67 & 424.78 & 39.23 & 203.69 & \textbf{10.03} & \textbf{664.46} & 16.40 & 424.69 \\
    FullPose & 8 & 122.64 & 65.21 & 73.59 & 106.16 & \textbf{44.89} & \textbf{145.50} & 88.60 & 99.94 \\
    FullPose & 12 & 181.99 & 43.80 & \textbf{77.27} & \textbf{101.23} & 114.87 & 88.29 & 147.66 & 63.65 \\
    \bottomrule
  \end{tabular*}
\end{table*}
\begin{table*}[t]
  \centering
  \caption{Serial Free-space performance at $B=32$. Each method reports median complete-call latency (ms) and returned-request throughput (req/s). Every workload uses 32 distinct source requests with one warm-up and three measured repetitions per packed request. Unsuccessful plans remain in all timing statistics.}
  \label{tab:performance-b32}
  \scriptsize
  \setlength{\tabcolsep}{3pt}
  \begin{tabular*}{\textwidth}{@{\extracolsep{\fill}}lcrrrrrrrr@{}}
    \toprule
     &  & \multicolumn{2}{c}{cuRobo} & \multicolumn{2}{c}{IK+TOPPRA} & \multicolumn{2}{c}{NMG raw} & \multicolumn{2}{c}{NMG retimed} \\
    Family & $K$ & ms $\downarrow$ & req/s $\uparrow$ & ms $\downarrow$ & req/s $\uparrow$ & ms $\downarrow$ & req/s $\uparrow$ & ms $\downarrow$ & req/s $\uparrow$ \\
    \midrule
    \multicolumn{10}{l}{\textit{Franka}} \\
    Joint & 1 & 32.85 & 988.21 & \textbf{4.18} & \textbf{7682.05} & 14.90 & 2087.97 & 22.04 & 1474.88 \\
    Joint & 8 & 833.19 & 38.31 & \textbf{4.89} & \textbf{6672.92} & 26.05 & 1240.44 & 42.27 & 760.95 \\
    Joint & 12 & 645.38 & 49.46 & \textbf{4.84} & \textbf{6659.81} & 125.72 & 254.10 & 173.80 & 183.78 \\
    Position & 1 & 35.57 & 908.65 & 16.35 & 1940.28 & \textbf{16.24} & \textbf{1981.57} & 25.08 & 1282.98 \\
    Position & 8 & 247.94 & 128.81 & 148.82 & 217.92 & \textbf{88.89} & \textbf{360.19} & 116.46 & 275.40 \\
    Position & 12 & 371.86 & 85.66 & 178.58 & 182.42 & \textbf{27.54} & \textbf{1161.29} & 44.33 & 711.43 \\
    Orientation & 1 & 34.67 & 929.09 & 16.33 & 1965.91 & \textbf{7.40} & \textbf{4424.35} & 15.05 & 2024.99 \\
    Orientation & 8 & 245.56 & 130.26 & 97.86 & 326.64 & \textbf{12.69} & \textbf{2510.78} & 25.57 & 1176.10 \\
    Orientation & 12 & 365.48 & 87.42 & 146.03 & 219.85 & \textbf{17.85} & \textbf{1810.87} & 37.43 & 811.98 \\
    FullPose & 1 & 35.03 & 922.22 & 78.58 & 408.37 & \textbf{15.83} & \textbf{2031.43} & 29.06 & 1115.89 \\
    FullPose & 8 & 246.91 & 129.99 & 200.19 & 159.74 & \textbf{88.08} & \textbf{362.42} & 114.72 & 263.33 \\
    FullPose & 12 & 369.16 & 86.78 & 219.59 & 146.98 & \textbf{128.98} & \textbf{247.78} & 175.07 & 182.85 \\
    \bottomrule
  \end{tabular*}
\end{table*}

\paragraph{Native batch scaling.}
\label{app:batch-scaling}

\begin{figure*}[t]
  \centering
  \includegraphics[width=\textwidth]{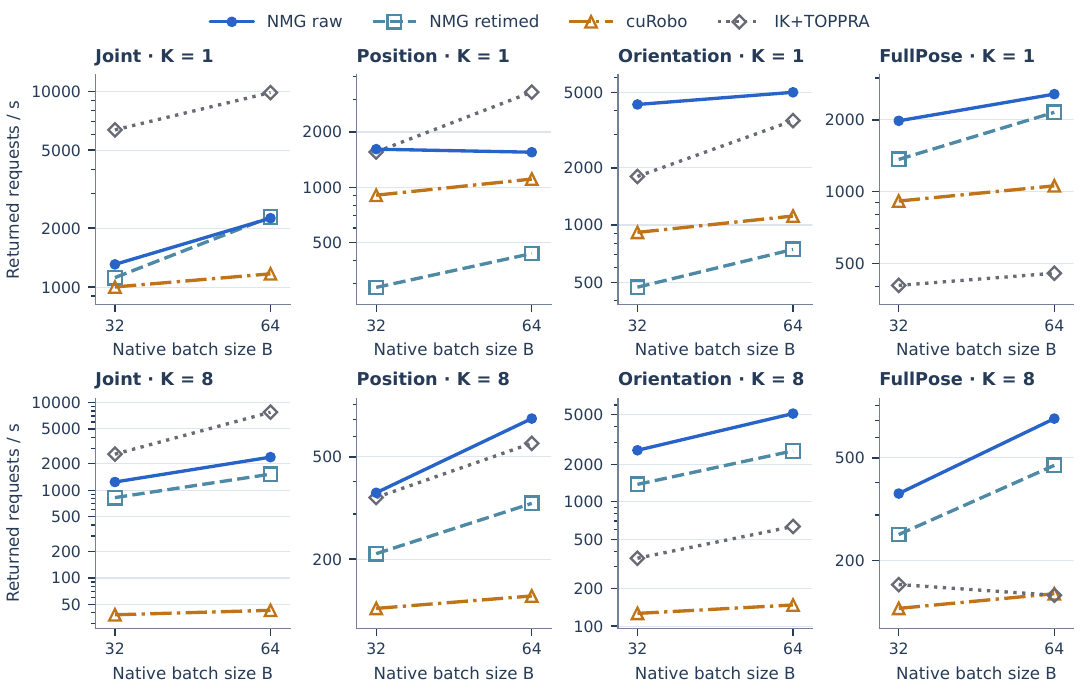}
  \caption{Franka batch throughput across homogeneous goal families at $K=1$ (top) and $K=8$ (bottom) for native $B=32,64$ (returned requests divided by measured call time, logarithmic vertical axes).}
  \label{fig:batch64-throughput}
\end{figure*}

Figure~\ref{fig:batch64-throughput} compares Franka throughput at native batch sizes $B=32$ and $B=64$ across all four homogeneous goal families at $K=1$ and $K=8$ (32 frozen requests per family, duplicated once to fill $B=64$, with one warm-up and five serial measured calls per point, retaining unsuccessful outputs).

\clearpage
\subsection{Upcoming-Goal Lookahead Ablation Details}
\label{app:context-details}

\paragraph{Gated future architecture.}
The lookahead variant keeps the active-goal backbone unchanged and adds a gated cross-attention residual over upcoming slots $i>i_t$\ifstandalonesupplement\else\ (Figure~\ref{fig:policy-arch})\fi.
Each slot $i>i_t$ projects its normalized-then-masked features $\hat{z}_{t,i}$ and mask $m_i$ (\ifstandalonesupplement Section\else Appendix\fi~\ref{app:policy-representation}) to width $256$, adds a goal-type embedding and a linear projection of relative offset $i-i_t$, and applies LayerNorm.
A linear query from $h_t\in\mathbb{R}^{512}$ attends over all valid future slots ($i>i_t$), projects back to $\mathbb{R}^{512}$, scales by a scalar sigmoid gate $g(h_t)$ initialized to $0.1$, and adds the result $\Delta h_t$ to $h_t$ before the actor MLP ($\Delta h_t=0$ when $i_t=K$).

\begin{figure*}[t]
  \centering
  \includegraphics[width=\textwidth]{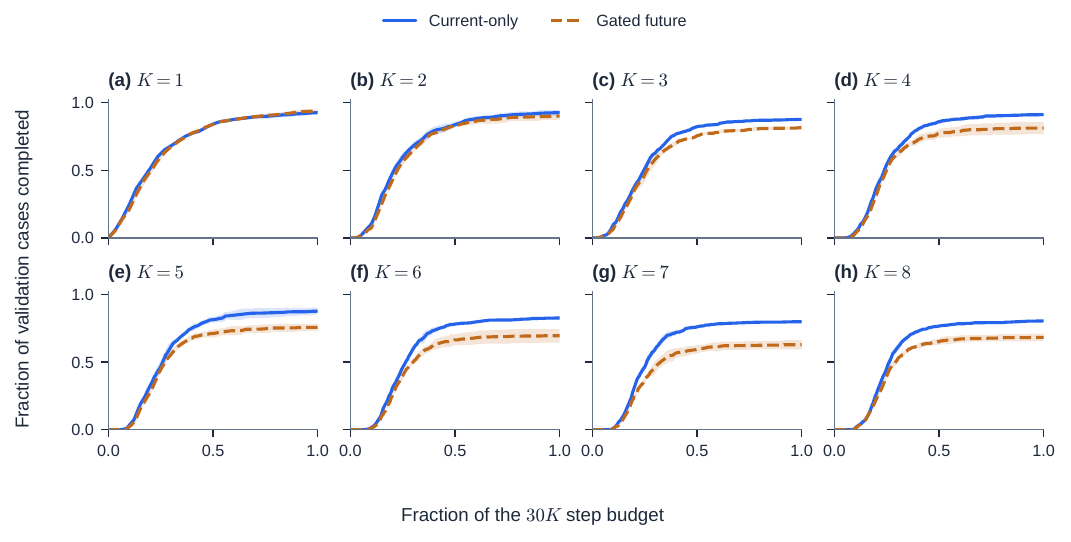}
  \caption{Cumulative fraction of validation cases completed as a function of the $30K$ step budget across $K=1,\ldots,8$ on Franka FR3 (3-seed mean $\pm 1$ s.d., 256 cases per $K$).}
  \label{fig:context-completion}
\end{figure*}

\paragraph{Completion steps and counterfactual arrival probe.}
Shared completion steps average over $K=4\text{--}8$ validation requests solved by both variants within each seed (821, 893, and 876 cases for seeds 2051--2053), while all-case normalized steps assign unsolved requests the full $30K$ horizon and divide by $30K$ across all 2,048 validation cases (Figure~\ref{fig:context-completion}).
To verify whether the lookahead policy actively adjusts arrival postures, we evaluate 32 counterfactual two-stage pairs (16 Position and 16 Orientation first goals $c_1$, each paired with two distinct Joint second goals $c_2$ from the same start $q_0$).
For pairs in which a policy reaches $c_1$ under both $c_2$ targets, we measure the $L_2$ joint distance $\|q_a-q_b\|_2$ between the two arrival postures and replay the current-only policy from each posture toward either the anticipated $c_2$ (matched) or the alternative $c_2$ (swapped) under a 30-step budget (Table~\ref{tab:context-probe}).
The gated-future policy shifts arrival postures at $c_1$ by $2.24$\,rad and finishes matched second stages in $3.42$ steps versus $9.66$ when swapped, whereas the current-only policy arrives at identical postures and takes $6.63$ steps either way.

\begin{table*}[t]
  \centering
  \caption{Counterfactual arrival probe (3-seed mean $\pm$ sample s.d.). Eligible pairs are listed by seed (2051/2052/2053), out of 32 each. Failure rows give pooled failures/trials, and suffix steps assign failures the 30-step budget.}
  \label{tab:context-probe}
  \small
  \begin{tabular}{@{}lrr@{}}
    \toprule
    Metric & Current-only & Gated future \\
    \midrule
    Native $K=1$ success (\%) & $98.96 \pm 1.80$ & $98.96 \pm 1.80$ \\
    Native $K=2$ success (\%) & $98.44 \pm 2.71$ & $94.27 \pm 3.25$ \\
    Eligible pairs & 32/32/31 & 29/26/30 \\
    Arrival $\ell_2$ (rad) & $0.00 \pm 0.00$ & $2.24 \pm 0.11$ \\
    Matched steps & $6.63 \pm 0.13$ & $3.42 \pm 0.63$ \\
    Swapped steps & $6.63 \pm 0.13$ & $9.66 \pm 0.47$ \\
    Matched suffix failures & $1/190$ & $1/170$ \\
    Swapped suffix failures & $1/190$ & $0/170$ \\
    \bottomrule
  \end{tabular}
\end{table*}

\end{document}